\documentclass[]{interact}

\usepackage{epstopdf}
\usepackage{subfigure}

\usepackage{makecell}
\usepackage{threeparttable}
\usepackage{ulem}
\usepackage{url}
\usepackage[mathlines]{lineno}

\usepackage{graphicx}
\usepackage{float}
\usepackage[section]{placeins}
\usepackage{subcaption}
\usepackage{booktabs} 
\usepackage{caption}
\usepackage{setspace}
\usepackage{multirow}
\usepackage{pifont}
\usepackage{hyperref}
\usepackage{xcolor}      
\usepackage{natbib}
\bibpunct[, ]{(}{)}{;}{a}{}{,}
\renewcommand\bibfont{\fontsize{10}{12}\selectfont}

\theoremstyle{plain}

\theoremstyle{definition}

\theoremstyle{remark}

\begin{document}

\articletype{Research Article}

\title{Learning Heterogeneous Spatial Frequency Mappings for SAR-to-Optical Image Translation via Mixture-of-Experts Routing}

\author{
\name{He Gao\textsuperscript{a},
Baoxiang Huang\textsuperscript{a,b,*}\thanks{\textsuperscript{*} Corresponding Author: Baoxiang Huang. Email: hbx3726@163.com},
Milena Radenkovic\textsuperscript{e}
and Ge Chen\textsuperscript{c,d}}
\affil{\textsuperscript{a}School of Computer Science and Technology, Qingdao University, China;
\textsuperscript{b}Laboratory for Regional Oceanography and Numerical Modeling, Qingdao Marine Science and Technology Center, China;
\textsuperscript{c}Department of Marine Technology, Ocean University of China, Qingdao, China;
\textsuperscript{d}Laboratory for Regional Oceanography and Numerical Modeling, Department of Ocean Big Data and Prediction, Laoshan Laboratory, China;
\textsuperscript{e}School of Computer Science and Information Technology, The University of Nottingham, United Kingdom}
}

\maketitle

\begin{abstract}
SAR-to-optical image translation (S2OIT) aims to convert all-weather, day-and-night Synthetic Aperture Radar (SAR) observations into intuitive optical representations. 
However, this translation is fundamentally challenged by a cross-frequency uncertainty: high spatial frequency responses in SAR images can indicate either sharp boundaries that must be preserved or speckle that should be smoothed, while low spatial frequency responses can represent homogeneous areas or require the generation of fine textures. Existing shared generators or fixed frequency decomposition strategies usually adopt a unified mapping rule, making it difficult to handle such cross-frequency ambiguity. 
To address this, we propose CFMoE-GAN, a Cross-Frequency Mixture of Experts Generative Adversarial Network. Our model uses a Prior Guided Routing Bridge (PGRB) to extract multi-scale structural cues from the SAR input, employing spatial affine modulation to stably guide expert selection. The core Cross-Frequency Mixture of Experts (CF-MoE) module dynamically decouples low- and high-frequency features, routing them to specialized experts for distinct frequency transformations. To ensure structural coherence, we introduce a Relational Perceptual Consistency Loss (RPCL) that leverages multi-layer tokens and self-similarity from a frozen DINO encoder to preserve both local content and global relationships. Experiments on three benchmark datasets show that CFMoE-GAN outperforms existing state-of-the-art methods in reconstruction fidelity and other respects.
\end{abstract}


\section{Introduction}
\begin{figure}[t]
    \centering
    \includegraphics[width=\textwidth]{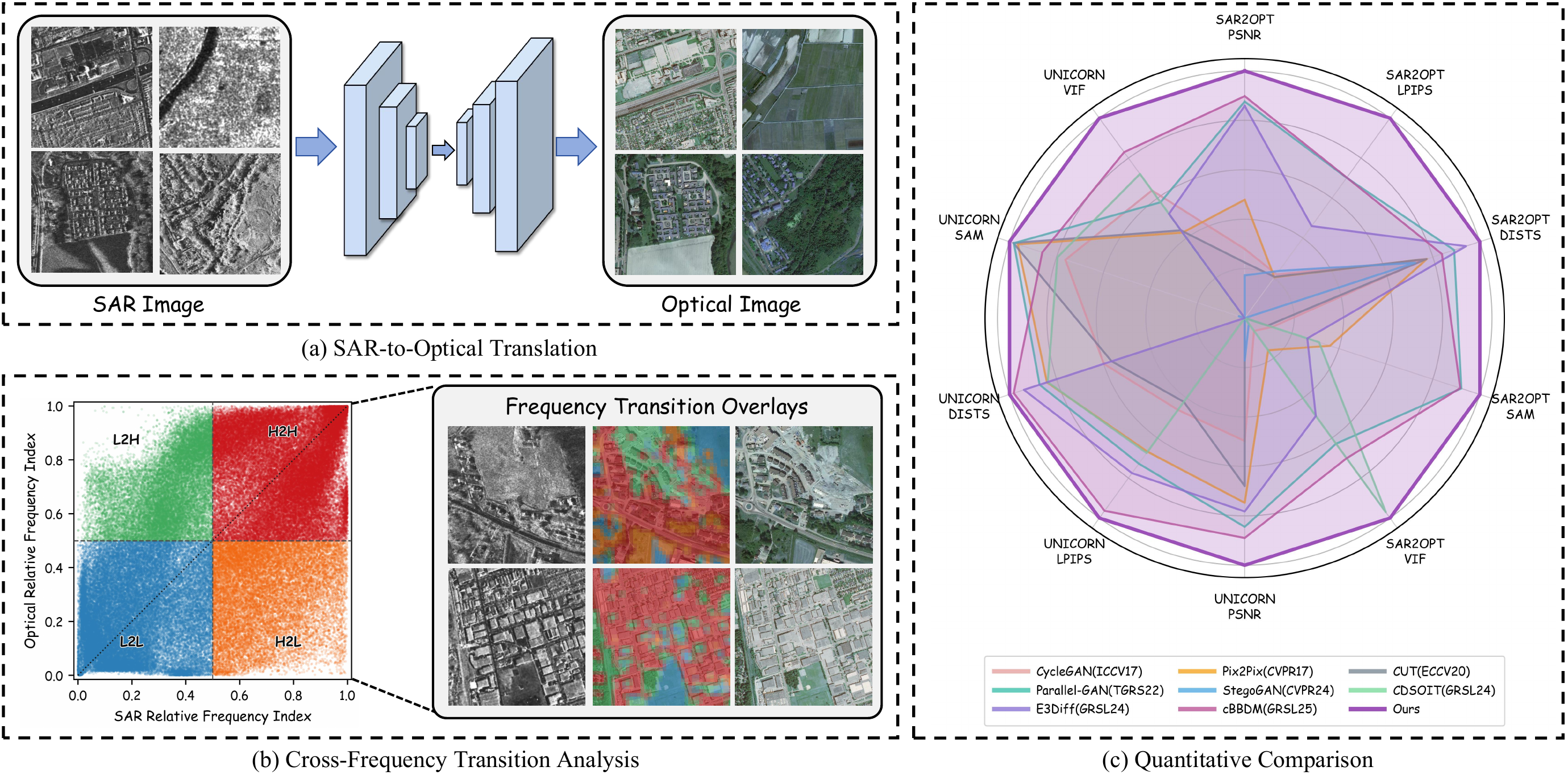}
    \caption{Overview of S2OIT, cross-frequency transfer analysis, and quantitative comparison. (a) Optical image generation from SAR observations. (b) Local patch-level cross-frequency transfer analysis, showing both same frequency transfer (L2L and H2H) and cross-frequency transfer (L2H and H2L). (c) Quantitative comparison on representative metrics.}
    \label{fig:motivation}
\end{figure}

SAR-to-Optical Image Translation (S2OIT) maps synthetic aperture radar (SAR) observations to optical images, as illustrated in Fig.~\ref{fig:motivation}(a), and is a representative cross-sensor translation task in multimodal remote sensing generation. This task serves urban monitoring, disaster assessment, multimodal fusion, target interpretation, and other scenarios~\citep{li2022multiscale}, and requires a stable correspondence between SAR geometry and optical appearance. Unlike ordinary appearance transfer, SAR images record microwave backscattering and are jointly affected by speckle, layover, shadow, and imaging geometry~\citep{mao2023radio}. Optical images mainly present surface reflectance, color texture, and semantic layout~\citep{cheng2020remote}. The two modalities encode the same scene in different ways, which makes the mapping from SAR responses to optical appearance inherently non-unique.

Research on S2OIT has moved from generic conditional image translation to models designed for remote sensing. \citet{zhao2022comparative} applied early GAN-based image translation frameworks to SAR-to-optical mapping. \citet{wang2022sar} proposed Parallel-GAN, where hierarchical latent features help maintain structural consistency. Later generator designs focus on global semantics, local detail, and auxiliary priors. The HVT-cGAN proposed by \citet{zhao2025hvtcgan} combines CNNs with Vision Transformers and fuses multi-scale information through attention. \citet{xu2026internimage} use InternImage and DCNv3 as backbones, followed by cascaded multihead attention, to represent large-scale context and regional detail. \citet{liang2026agpa} add pseudo scattering patterns and geographic landscape structure alignment in AGPA-CGAN, so geospatial priors can guide SAR-to-optical generation. For limited paired data, \citet{yang2025s3oil} use cross-set alignment matching, multiscale matching, and semantic consistency. 

Another line of work investigates frequency domain representations and diffusion processes. Here, frequency domain representation describes an image or feature map in terms of components at different spatial frequencies, where spatial frequency characterizes how rapidly a signal varies with spatial position. Components at low frequencies primarily represent slowly varying structures at large spatial scales and smooth regions, whereas those at high frequencies mainly capture rapid variations associated with edges, fine textures, and noise responses. \citet{li2022multiscale} decompose optical targets into low-frequency content and high-frequency details with wavelet feature learning to improve texture recovery. \citet{wei2023cfrwd} combine cross fusion reasoning with wavelet decomposition, retaining multi-scale semantic and detail information while suppressing high-frequency speckle noise. \citet{qin2024sfdiff} and \citet{du2025diffusion} add spatial frequency refinement or wavelet-enhanced alignment to diffusion translation frameworks, mainly to reduce low-frequency distribution gaps and refine high-frequency details. \citet{zhang2022sar} study denoising in smooth regions and structure preservation with neural partial differential equations. Diffusion-based methods improve training stability and distribution modeling in S2OIT. \citet{shi2024braininspired} use self-attention and long skip connections to strengthen feature extraction and reduce GAN instability. \citet{bai2023conditional}, \citet{qin2024efficient}, and \citet{kim2025conditional} study conditional diffusion, one-step diffusion, and Brownian bridge diffusion model, respectively, to improve perceptual quality or sampling efficiency. \citet{do2026cdiffset} handle local misalignment and temporal differences in SAR--EO samples with pretrained latent diffusion and a confidence-guided loss. \citet{zhao2025rlidm} combine robust layout estimation with iterative diffusion refinement to improve global structure and local texture. \citet{he2025dogan}, \citet{zhou2026description}, and \citet{chen2026towards} introduce optical priors or semantic consistency constraints from pretrained representations or text descriptions to reduce cross-modal ambiguity. These methods improve structure preservation, texture generation, and perceptual quality, but most frequency processing still relies on fixed decompositions, shared refinement modules, or a single diffusion process. This usually treats SAR low-frequency and high-frequency responses as if they followed consistent transfer rules in the optical domain. In practice, local frequency responses are less regular. SAR high-frequency may come from real object boundaries, strong scattering, or speckle, while SAR low-frequency regions may correspond to vegetation texture, material details, or fine-grained land cover in optical images. The problem is therefore not only to separate low and high frequencies. The model must also decide whether each local SAR response should be preserved, suppressed, or transformed when generating the optical image.

To examine this mismatch, we compute local SAR--optical frequency statistics. As shown in Fig.~\ref{fig:motivation}(b), each paired image is divided into patches. A Gaussian filter gives the low-frequency component of each patch, and subtracting it from the original patch gives the high-frequency residual, which contains edges, textures, and speckle responses. We use the mean residual magnitude as the local high-frequency strength, and convert the SAR and optical values into dataset-wide percentile ranks so that the two modalities can be compared on the same relative scale. The statistics show that the joint distribution contains persistent low-to-high (L2H) and high-to-low (H2L) components alongside the two types of within-frequency transfer, low-to-low (L2L) and high-to-high (H2H). L2H patches are smooth in SAR but textured in the optical image. H2L patches contain strong SAR high-frequency responses but appear smoother in the optical image. The overlay visualization shows that all four transfer types can appear within the same scene, so the transfer type cannot be inferred from an image-level property alone. S2OIT therefore needs local frequency decisions, not only a global separation between low and high frequencies. Some SAR high-frequency responses should be kept as object boundaries, while others should be suppressed as pseudo high-frequency or speckle. Conversely, smooth SAR regions may still require optical details for vegetation canopies, material textures, or fine-grained land cover. We therefore model S2OIT as four frequency transfer paths: L2L for smooth structure preservation, L2H for texture generation, H2L for pseudo high-frequency suppression, and H2H for edge and boundary retention. The generator must select among these paths at different spatial locations and use path-specific representations matched to the target optical frequency state.

Inspired by the above cross-frequency mismatch, we propose the Cross-Frequency Mixture of Experts Generative Adversarial Network (CFMoE-GAN) to explicitly model the transfer relation from SAR frequency responses to optical texture frequencies within a conditional generation framework. CFMoE-GAN uses a Swin Transformer encoder-decoder as the backbone, and introduces a Cross-Frequency Mixture of Experts (CF-MoE) module in the decoding stage to perform content adaptive cross-frequency feature transformation. Specifically, we first design a Prior Guided Routing Bridge (PGRB), which progressively extracts relatively stable structural priors from the raw SAR input and provides geometric evidence for expert routing through spatial affine modulation, avoiding interference from SAR speckle residuals in the decoder during path selection. Based on this, CF-MoE obtains a low-frequency structural base and high-frequency residual signals through dynamic frequency-aware decoupling, uses Macro Cross-Frequency MoE to perform spatially adaptive routing among the four paths L2L, L2H, H2L, and H2H, and further employs Micro Intra Group MoE to select fine-grained sub-experts within each path. This hierarchical design enables the model to adapt the fusion weights of paths that preserve or change frequency within each of the low- and high-frequency groups according to local features. By combining the outputs of the expert groups, it reconstructs the feature representation for optical image generation.
Cross-frequency routing enhances the generator's adaptability in synthesizing local textures and suppressing high-frequency components, but pixel reconstruction and adversarial supervision struggle to explicitly constrain cross-region dependencies after local transformations. To address this issue, we further introduce a Relational Perceptual Consistency Loss (RPCL), which leverages multi-layer token features from a frozen DINO encoder to constrain local perceptual content while preserving nonlocal structural organization through token self-similarity relations. As summarized in Fig.~\ref{fig:motivation}(c), CFMoE-GAN exhibits a consistently favorable overall metric profile compared with representative existing methods on the SAR2Opt and UNICORN datasets. The main contributions of this paper are summarized as follows:

\begin{itemize}
    \item 
    We propose CFMoE-GAN, which integrates a Cross-Frequency Mixture of Experts (CF-MoE) module within a Swin Transformer decoder. Unlike conventional unified mapping approaches, our framework adaptively allocates distinct transformation strategies to different spatial regions, thereby explicitly handling smooth structure preservation, texture generation, high-frequency noise suppression, and boundary retention within a single architecture.
    \item 
    We design the Prior Guided Routing Bridge (PGRB), which extracts multi-scale structural priors directly from the raw SAR input. Through spatial affine modulation, PGRB provides reliable geometric evidence that guides the routing process, ensuring that frequency features are consistently dispatched to the most appropriate experts.
    \item 
    We introduce the Relational Perceptual Consistency Loss (RPCL), which complements conventional pixel-level and adversarial objectives. RPCL jointly enforces multi-level perceptual fidelity and cross-region self-similarity constraints using a frozen DINO encoder. This design effectively restores local optical appearance while penalizing textures that violate the global relational structure of the scene.
    \item 
    We conduct extensive experiments on three publicly available SAR-optical benchmarks—SAR2Opt, UNICORN, and QXS-SAROPT. Systematic comparisons with state-of-the-art (SOTA) methods demonstrate that CFMoE-GAN  achieves superior performance in both reconstruction fidelity and structural realism, validating its effectiveness.
\end{itemize}

The rest of this paper is organized as follows. Section \ref{Related_Work} reviews related work. Section \ref{Methodology} introduces the overall framework of CFMoE-GAN. Section \ref{Experiments} presents experimental results and analysis. Section \ref{Conclusion} concludes the paper and discusses limitations and future directions.

\section{Related Work} \label{Related_Work}

\subsection{SAR-to-Optical Image Translation}

S2OIT aims to generate images from SAR observations that are more consistent with optical observations in structure, texture, and spectral distribution. However, because the two sensor types follow different imaging mechanisms, this mapping is inherently uncertain. Existing studies usually model this task as conditional image translation. General GAN-based image translation frameworks can generate results with certain optical styles from SAR inputs~\citep{zhao2022comparative}. Parallel-GAN further uses hierarchical latent features to constrain intermediate representations, enhancing structural consistency during S2OIT~\citep{wang2022sar}. These methods improve global layout and visual naturalness, but the generator usually still learns a single shared transformation from SAR features to optical features. From a frequency perspective, this shared transformation implicitly assumes that structure preservation, texture generation, and noise suppression can be completed by the same feature path, making it difficult to determine whether a local SAR response should be retained as an optical edge, suppressed as speckle noise, or transformed into fine-grained optical texture.

To alleviate this issue, recent works introduce spatial and frequency priors to better handle high-frequency details and SAR-specific noise. WFLM-GAN decomposes the optical into low-frequency content and high-frequency details through wavelet feature learning, allowing the generator to learn wavelet domain targets rather than directly learning a full image mapping~\citep{li2022multiscale}. CFRWD-GAN combines cross fusion reasoning with wavelet decomposition, preserving high-resolution details and low-resolution semantic features while processing speckle noise in high-frequency components~\citep{wei2023cfrwd}. S2O-NPDE models the problem from the perspective of neural partial differential equations and uses a module inspired by Perona--Malik diffusion to remove noise in smooth regions while preserving geometric structure~\citep{zhang2022sar}. Furthermore, SFDiff and DGD-S2O introduce frequency modeling into diffusion translation frameworks, using spatial frequency refinement or wavelet-enhanced alignment to alleviate low-frequency distribution differences and optimize high-frequency details~\citep{qin2024sfdiff,du2025diffusion}. DualCDM jointly models spatial and frequency correlations within conditional diffusion and applies adaptive spectral recalibration to SAR conditioning features~\citep{ma2026dualcdm}. These works show that S2OIT cannot be simply regarded as a pure spatial domain mapping. SAR high-frequency responses may correspond to real object boundaries that should be preserved, or may come from speckle and scattering artifacts that should be smoothed. However, existing frequency-aware methods mostly rely on fixed decomposition, fixed refinement, or global shared constraints, and have not dynamically selected different cross-frequency conversion paths for different regions.

Diffusion models and semantic prior methods further improve translation quality by enhancing generation stability and cross-modal consistency. Conditional diffusion models, one-step diffusion models, and Brownian bridge diffusion models have been used to narrow the SAR--optical domain gap and improve perceptual quality~\citep{bai2023conditional,qin2024efficient,kim2025conditional}. CRDRS uses a conditional GAN to generate a coarse optical prediction, followed by residual diffusion refinement conditioned on the SAR image and the coarse prediction~\citep{zhang2026conditional}. Another group of methods introduces stronger external priors. DOGAN extracts multiscale optical priors from a pretrained DINO model and enhances optical texture synthesis through prior adaptation and intermediate feature alignment~\citep{he2025dogan}. STCC uses descriptions generated from paired optical images to impose semantic and texture consistency constraints during training~\citep{zhou2026description}. PCGL-GAN improves structure recovery and detail preservation through perceptual correlative learning and global local feature collaboration~\citep{chen2026towards}. These methods indicate that external priors and semantic constraints help reduce cross-modal ambiguity, but they do not explicitly decouple and model the cross-frequency mappings from SAR frequency responses to optical texture frequencies. To address this issue, we design CFMoE-GAN to model these mappings through four types of expert paths. In contrast to the prior adaptation and intermediate feature alignment used in DOGAN, RPCL uses frozen DINO representations to constrain the multilevel perceptual content and token relations of generated and ground-truth optical images.

\begin{figure}[t]
    \centering
    \includegraphics[width=\textwidth]{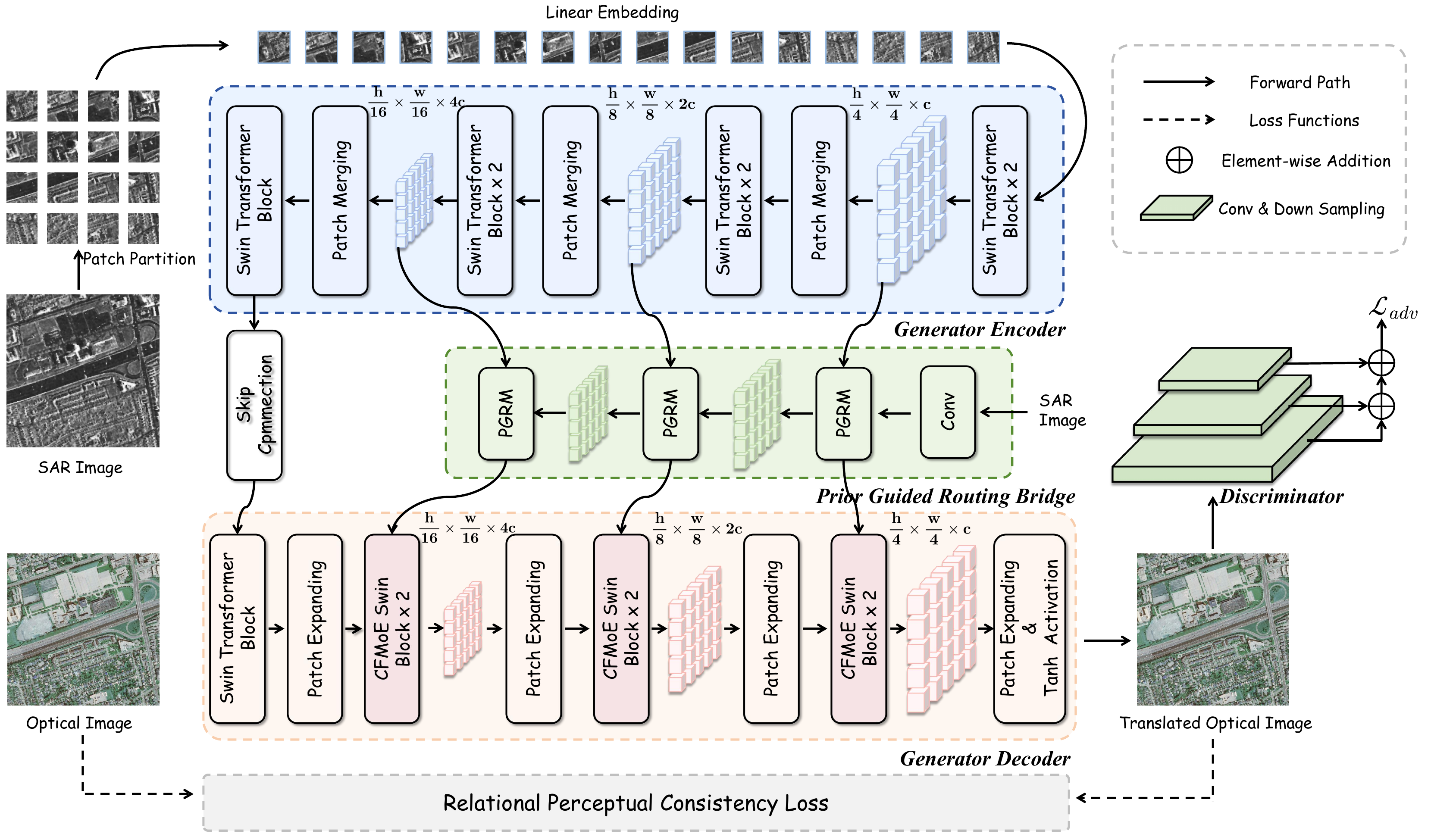}
    \caption{Overall model architecture of CFMoE-GAN. A Swin Transformer encoder extracts multiscale features from the SAR input. The Prior Guided Routing Bridge (PGRB) modulates skip connection features using structural priors extracted from the original SAR image, providing guidance for routing in the Cross-Frequency Mixture of Experts (CF-MoE) module in the decoder. The decoder generates an optical image through progressive upsampling; a conditional discriminator provides adversarial supervision for SAR--optical image pairs, while the Relational Perceptual Consistency Loss (RPCL) constrains perceptual content and token relations between generated and ground-truth optical images.}
    \label{fig:cfmoe-gan-overall}
\end{figure}

\subsection{Mixture of Experts}

Mixture of Experts (MoE) dynamically selects a set of specialized experts for different inputs through a router, thereby expanding model capacity while keeping the computation of a single pass relatively controllable. Early MoE combined gating networks with local experts to learn different function approximations according to input regions~\citep{jacobs1991adaptive,jordan1994hierarchical}. Later, Sparsely Gated MoE used Top-$k$ gating to activate only a small number of experts, making conditional computation a trainable structure in large-scale neural networks again~\citep{shazeer2017outrageously}. In Transformer architectures, GShard, Switch Transformer, and GLaM usually replace feed forward networks with sparse MoE layers and use load balancing constraints to alleviate expert collapse, achieving a better scaling relation between parameter capacity and practical computation cost~\citep{lepikhin2020gshard,fedus2022switch,du2022glam}. These works show that the key design of MoE has evolved from early local expert modeling to sparse routing, expert load balancing, and large-scale conditional computation.

Applications of MoE in vision and multimodal learning further show that dynamic expert selection is suitable not only for language models, but also for image tokens and cross-modal representations. V-MoE replaces part of the MLP layers in ViT with sparsely activated expert layers, allowing image tokens to be routed to different experts according to content~\citep{riquelme2021scaling}. LIMoE combines language image contrastive learning with sparse experts, allowing experts to naturally form certain modality specialization during training~\citep{mustafa2022multimodal}. In addition, DeepSeekMoE in general MoE architectures further decomposes standard feed forward experts into finer units and introduces shared experts to capture common knowledge, while routed experts focus more on input-dependent differentiated knowledge~\citep{dai2024deepseekmoe}. In image fusion and restoration tasks, different frequency components and degradation types require distinct forms of processing; related studies therefore use MoE to assign specialized roles to experts. FAME combines learned frequency separation with high and low frequency experts for pansharpening~\citep{he2024frequency}. MoCE-IR adapts to various image degradations through experts with different capacities and receptive fields, together with routing at the image level~\citep{zamfir2025complexity}. Inspired by this idea, for the non unique mapping problem caused by imaging mechanism differences in S2OIT, we introduce dynamic expert selection from MoE into this task, and use different expert branches to adapt to the frequency and semantic conversion demands of different regions, thereby alleviating the difficulty of using a single shared transformation to simultaneously handle structure preservation, texture generation, and noise suppression.

\section{Methodology}\label{Methodology}

\subsection{Overall Architecture}

Given a SAR--optical image pair dataset $\{(\mathbf{s}_i,\mathbf{o}_i)\}_{i=1}^{N}$, where $\mathbf{s}_i\in\mathbb{R}^{H\times W\times 3}$ denotes the SAR input and $\mathbf{o}_i\in\mathbb{R}^{H\times W\times 3}$ denotes the corresponding ground-truth optical image, our goal is to learn a conditional generator $G_{\theta}$ that maps a SAR image to an optical image $\hat{\mathbf{o}}=G_{\theta}(\mathbf{s})$, and a conditional discriminator $D_{\phi}$ that distinguishes real image pairs $(\mathbf{s},\mathbf{o})$ from generated image pairs $(\mathbf{s},\hat{\mathbf{o}})$. The core difficulty of this task is that SAR frequency responses and optical textures have an ambiguous one-to-many correspondence, making it difficult for a standard decoder with shared parameters to simultaneously handle structure preservation, texture generation, and noise suppression.

\begin{figure}[t]
    \centering
    \includegraphics[width=0.8\textwidth]{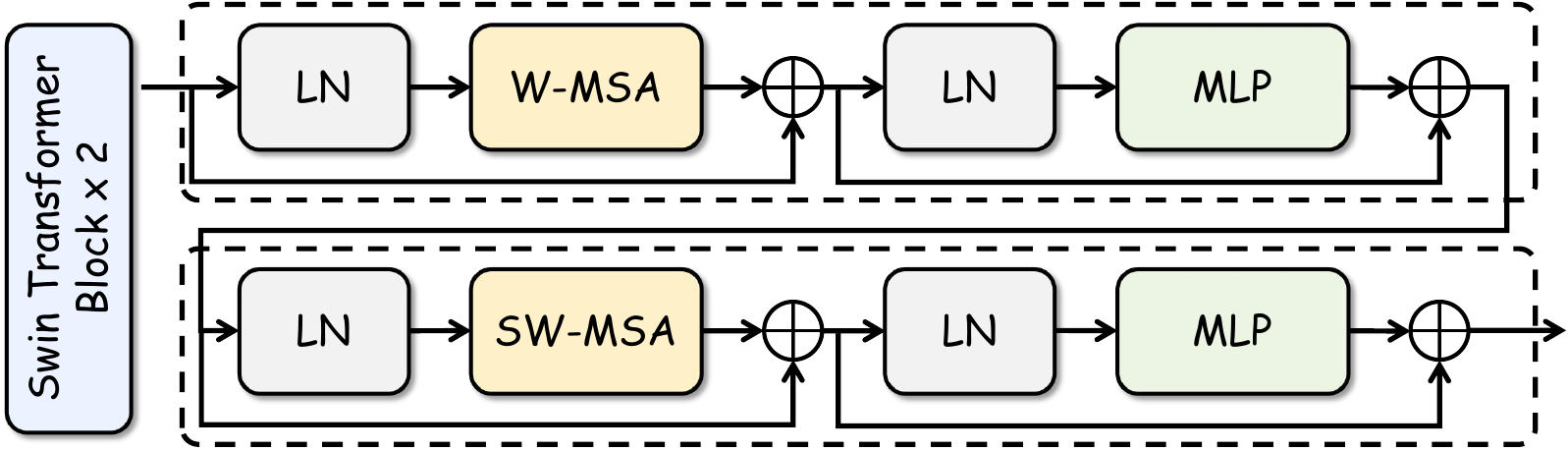}
    \caption{Vanilla Swin Transformer block used in the encoder. The two blocks successively apply window-based multihead self attention (W-MSA) and shifted window multi-head self attention (SW-MSA), each followed by a multilayer perceptron (MLP); layer normalization (LN) and residual connections are used in each sublayer.}
    \label{fig:encoder-swin-block}
\end{figure}

\begin{figure}[t]
    \centering
    \includegraphics[width=0.8\textwidth]{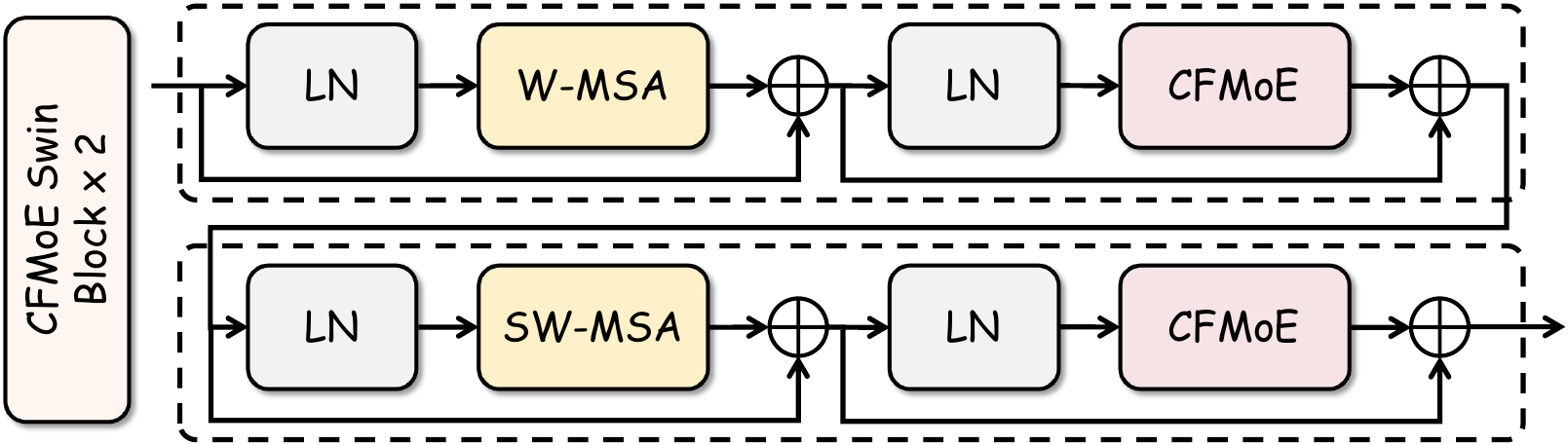}
    \caption{Structure of the CFMoE Swin block used in the decoder. The MLP following the attention sublayer in a standard Swin block is replaced with CF-MoE to perform feature transformations across frequencies that adapt to the input content; window-based multihead self attention (W-MSA) and  shifted window multi-head self attention (SW-MSA), layer normalization (LN), and residual connections are retained.}
    \label{fig:decoder-cfmoe-swin-block}
\end{figure}

To solve this problem, we propose the Cross-Frequency Mixture of Experts GAN (CFMoE-GAN). Its core idea is to explicitly model SAR structural priors and cross-frequency mapping relations in a unified conditional generation framework, as shown in Fig.~\ref{fig:cfmoe-gan-overall}. Specifically, CFMoE-GAN uses a Swin Transformer-based encoder-decoder generator $G_{\theta}$ as the backbone. The encoder and feature bottleneck retain vanilla Swin Transformer Blocks to extract global context and spatial semantic structure. The vanilla Swin Transformer block in the encoder is shown in Fig.~\ref{fig:encoder-swin-block}. In the decoder, we replace the vanilla multilayer perceptron (MLP) after the attention layer with the Cross-Frequency Mixture of Experts (CF-MoE) module, and the corresponding CFMoE Swin block is shown in Fig.~\ref{fig:decoder-cfmoe-swin-block}.
With this encoder-decoder in place, we design the Prior Guided Routing Bridge (PGRB), which progressively extracts structural priors from the raw SAR input and generates prior guided features through spatial affine modulation. Thus, skip connections not only transmit encoder semantic features, but also provide relatively stable geometric evidence for subsequent expert routing. Then, CF-MoE performs dynamic frequency decoupling on the fused features and conducts hierarchical routing in the cross-frequency path set $\mathcal{P}=\{\mathrm{L2L},\mathrm{L2H},\mathrm{H2L},\mathrm{H2H}\}$. Macro Cross-Frequency MoE selects paths including low-frequency preservation, low-frequency to high-frequency texture generation, high-frequency noise suppression, and high-frequency edge preservation. Micro Intra Group MoE further selects fine-grained sub-experts within each path, adapting to the one-to-many mapping from SAR frequency responses to optical texture frequencies. 
To enhance local cross-frequency transformations while maintaining perceptual and relational consistency, we introduce a Relational Perceptual Consistency Loss (RPCL), which leverages multilevel token features from a frozen pretrained vision encoder to constrain local perceptual content and uses token self-similarity relations to preserve nonlocal structural organization.
For the discriminator, we adopt a conditional convolutional discriminator architecture. The discriminator $D_{\phi}$ receives SAR--optical image pairs concatenated along the channel dimension and outputs the probability that the pair belongs to the real distribution.

\subsection{Prior Guided Routing Bridge}

In a vanilla encoder-decoder architecture, skip connections directly pass shallow encoder features to the decoder. However, in S2OIT, this direct transfer mechanism also introduces SAR-specific speckle into the decoder, thereby interfering with the routing decisions of the subsequent CF-MoE module. To solve this problem and provide reliable routing inputs for the expert network, we propose the Prior Guided Routing Bridge (PGRB) module. PGRB uses structural priors extracted from the SAR input image to apply Spatial Affine Modulation to the semantic features of the encoder.

\begin{figure}[t]
    \centering
    \includegraphics[width=0.8\textwidth]{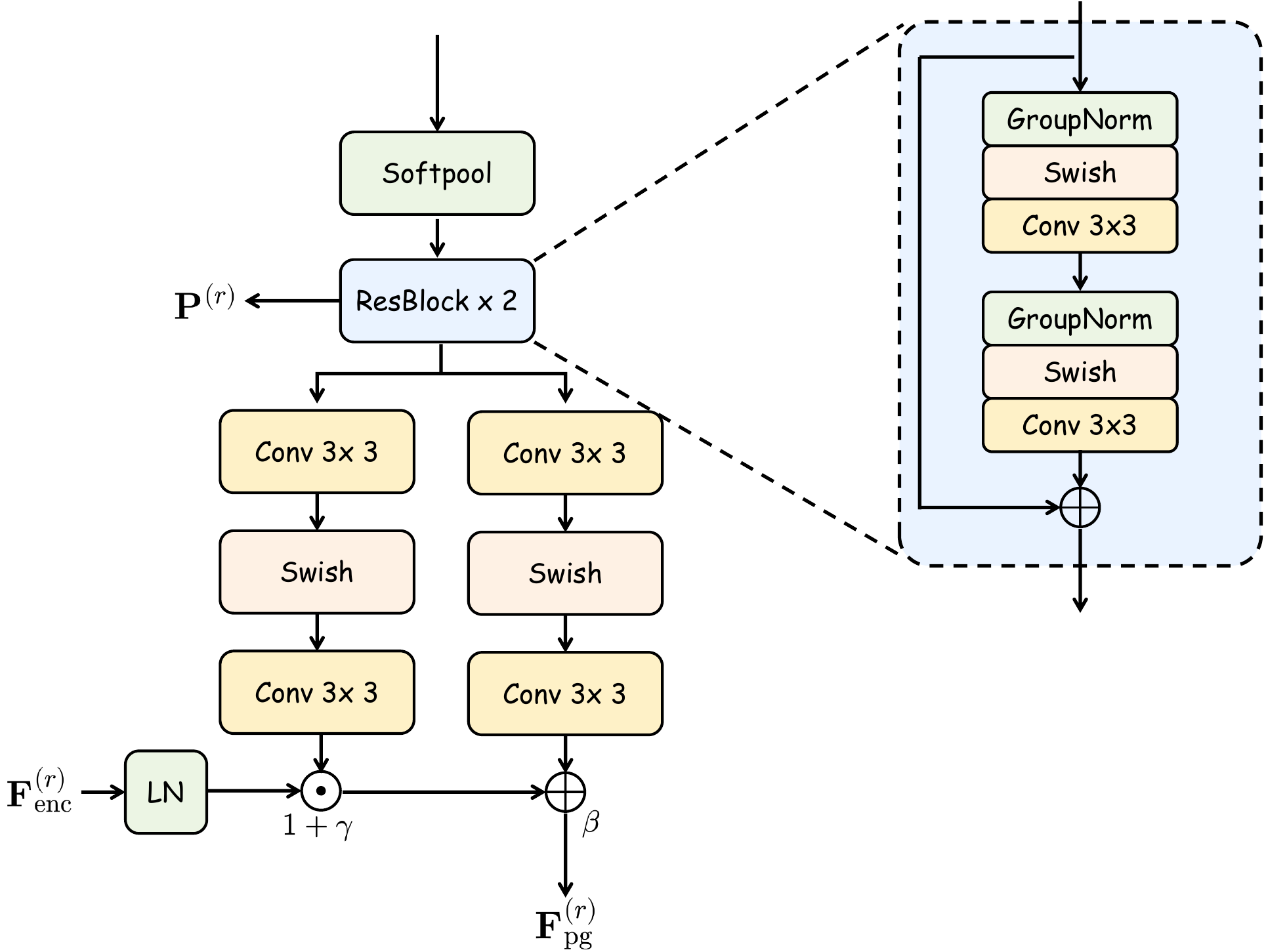}
    \caption{Structure of the Prior Guided Routing Module (PGRM). The input prior passes through SoftPool downsampling and two residual blocks to obtain the SAR structural prior $\mathbf{P}^{(r)}$ at the current scale; two convolutional branches use this prior to predict spatial scaling and shifting parameters, $\gamma$ and $\beta$, for affine modulation of the encoder features after layer normalization, yielding prior guided features $\mathbf{F}_{\mathrm{pg}}^{(r)}$ for subsequent routing.}
    \label{fig:pgrm}
\end{figure}

Let $\mathbf{F} \in \mathbb{R}^{H \times W \times C}$ be the semantic feature extracted by the encoder at scale $r$, and let $\mathbf{P}^{(r)}$ be the SAR structural prior feature maintained by the bridge network at the same scale. The structural prior information flows unidirectionally from shallow layers to deep layers. First, we use a $3\times3$ convolution layer to process the raw SAR image $\mathbf{s}$ and extract the initial prior feature $\mathbf{P}_{\mathrm{init}}$ at the original resolution:
\begin{equation}
\mathbf{P}_{\mathrm{init}}=\operatorname{Conv}_{3 \times 3}(\mathbf{s}).
\end{equation}
Then, PGRB processes features layer by layer through cascaded Prior Guided Routing Modules (PGRMs), whose structure is shown in Fig.~\ref{fig:pgrm}. At feature scale $r\in\mathcal{R}$, PGRM receives the prior feature from the higher resolution scale $r^{+}$. This feature is sequentially updated by SoftPool downsampling and two Residual Blocks:
\begin{equation}
\mathbf{P}^{(r)}
=\operatorname{ResBlock}^{\times 2}
\left(\operatorname{SoftPool}(\mathbf{P}^{(r^{+})})\right).
\end{equation}

For the shallowest scale, the input is the initial prior $\mathbf{P}_{\mathrm{init}}$. The updated prior feature $\mathbf{P}^{(r)}$ plays a dual role. On the one hand, it is passed to the next deeper PGRM. On the other hand, it generates the spatial scaling parameter $\boldsymbol{\gamma}^{(r)}$ and the shift parameter $\boldsymbol{\beta}^{(r)}$ through two independent convolution branches:

\begin{equation}
\begin{aligned}
& \boldsymbol{\gamma}^{(r)}=\operatorname{Conv}_{3 \times 3}\left(\operatorname{Swish}\left(\operatorname{Conv}_{3 \times 3}\left(\mathbf{P}^{(r)}\right)\right)\right), \\
& \boldsymbol{\beta}^{(r)}=\operatorname{Conv}_{3 \times 3}\left(\operatorname{Swish}\left(\operatorname{Conv}_{3 \times 3}\left(\mathbf{P}^{(r)}\right)\right)\right) .
\end{aligned}
\end{equation}

Finally, the PGRM module applies Layer Normalization to the encoder feature $\mathbf{F}_{\mathrm{enc}}^{(r)}$ and performs pixel wise affine modulation:
\begin{equation}
\mathbf{F}_{\mathrm{pg}}^{(r)}
=\operatorname{LN}(\mathbf{F}_{\mathrm{enc}}^{(r)})\odot
\left(1+\boldsymbol{\gamma}^{(r)}\right)
+\boldsymbol{\beta}^{(r)}.
\end{equation}
The modulated feature $\mathbf{F}_{\mathrm{pg}}^{(r)}$ is mainly used to compute routing weights in the CF-MoE module. Meanwhile, this feature is fused with the decoder upsampled feature to provide the expert network with features needed for transformation. 

\subsection{Cross-Frequency Mixture of Experts}
\begin{figure}[t]
    \centering
    \includegraphics[width=\textwidth]{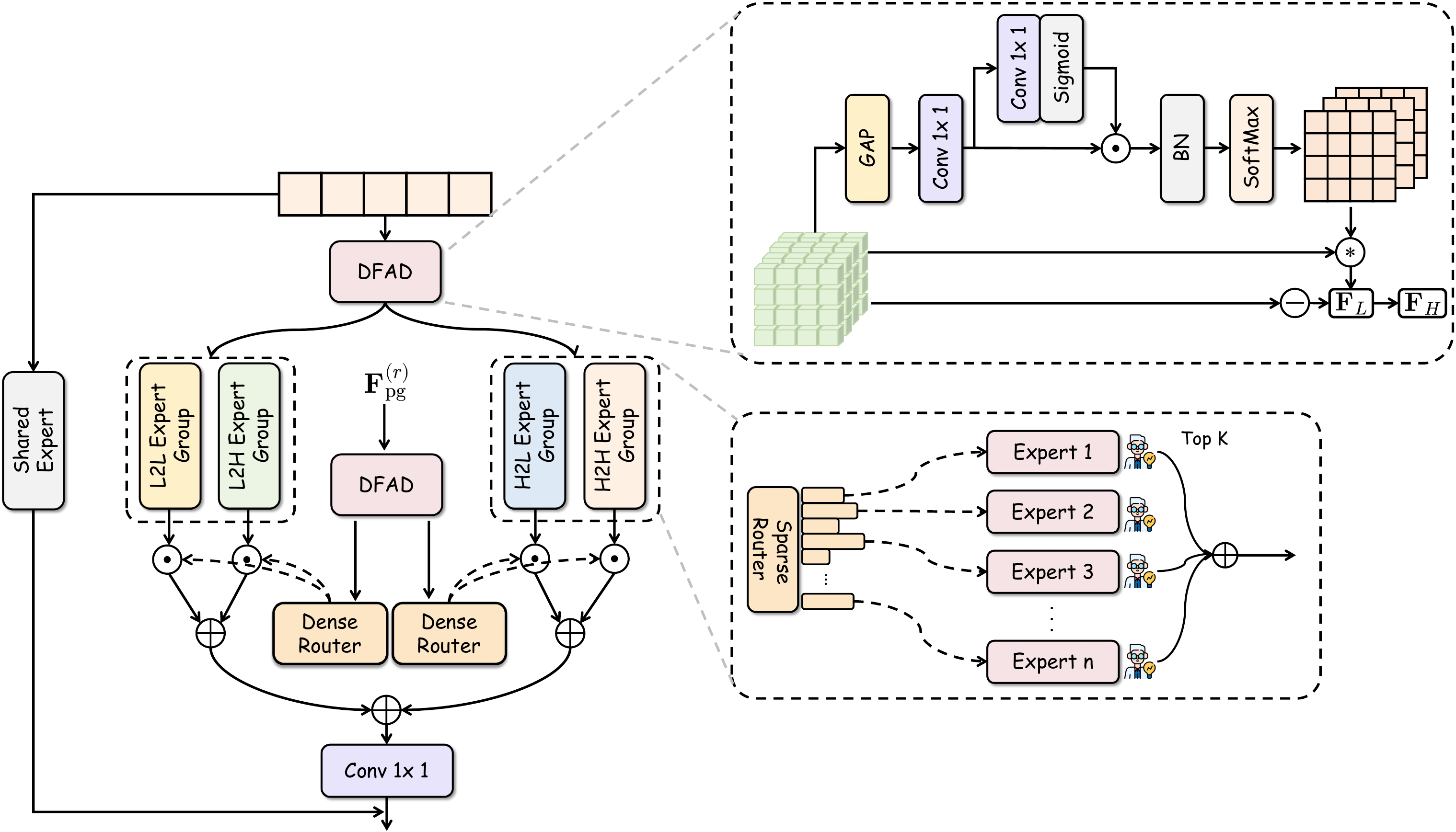}
    \caption{Architecture of the Cross-Frequency Mixture of Experts (CF-MoE) module. Dynamic Frequency-Aware Decoupling (DFAD) separates decoder features into low- and high-frequency components, and prior guided features are used to compute routing weights. Macro routing combines the corresponding paths separately within the low- and high-frequency source groups, while micro routing selects Top-$k$ subexperts within each path. After a $1\times1$ projection, the fused result is added to the output of the shared expert.}
    \label{fig:cf-moe}
\end{figure}

To effectively handle the complex frequency domain correspondence in S2OIT within a unified model, we introduce the hierarchical Cross-Frequency Mixture of Experts (CF-MoE) module in the decoder. This module combines Macro Cross-Frequency MoE and Micro Intra Group MoE routing mechanisms to make dynamic selections at the cross-frequency path level and the sub-expert level within each path, respectively, thereby adaptively modeling global structure and local details according to frequency responses in different regions. The overall structure of CF-MoE is shown in Fig.~\ref{fig:cf-moe}.

\subsubsection{Dynamic Frequency-Aware Decoupling}

To model spatial frequency transformations between SAR and optical images, smooth structures and local variations need to be separated in feature space. Local changes in SAR images may reflect differences in backscatter at ground object boundaries or include speckle fluctuations arising from coherent imaging; whether they should be retained or suppressed in the optical domain depends on scene content. To this end, we design the Dynamic Frequency-Aware Decoupling (DFAD) module, which generates dynamic filter kernels for individual channel groups from the input context and decomposes the input features into a low frequency structural base and a high frequency residual signal, allowing this decomposition to adapt to the feature distributions of different samples. Specifically, for an input feature $\mathbf{F} \in \mathbb{R}^{B \times C \times H \times W}$, we divide its channels into $g$ groups, where $B$ denotes the batch size. DFAD first uses global average pooling (GAP)   and a $1\times1$ convolution to generate the kernel parameters $\hat{\mathbf{F}}$, and then predicts candidate dynamic low-pass convolution kernels through a gating mechanism:

\begin{equation}
\begin{aligned}
\hat{\mathbf{F}} & =\operatorname{Conv}_{1 \times 1}(\operatorname{GAP}(\mathbf{F})), \\
\tilde{\mathbf{K}}_{\mathrm{low}} & =\hat{\mathbf{F}} \odot \operatorname{Sigmoid}\left(\operatorname{Conv}_{1 \times 1}(\hat{\mathbf{F}})\right) ,
\end{aligned}
\end{equation}
where $\text{GAP}(\cdot)$ and $\operatorname{Conv}_{1 \times 1}(\cdot)$ denote global average pooling and the $1 \times 1$ convolution operation, respectively, and $\odot$ denotes the Hadamard product. The first $1\times1$ convolution maps the pooled features from $B\times C\times1\times1$ to kernel parameters of shape $B\times(gk_f^2)\times1\times1$, and the gating operation preserves this shape.
To ensure that the dynamic kernel weights are nonnegative and sum to $1$, we reshape the kernel parameters after BN to $B\times g\times k_f^2$, apply Softmax over the $k_f^2$ kernel positions in each group, and then restore them as 2D kernels of shape $B\times g\times k_f\times k_f$:
\begingroup
\begin{equation}
\mathbf{K}_{\mathrm{low}}
=
\operatorname{Softmax}\!\left(
\operatorname{BN}(\tilde{\mathbf{K}}_{\mathrm{low}})
\right).
\end{equation}
\endgroup
where $\mathbf{K}_{\mathrm{low}}\in \mathbb{R}^{B\times g\times k_f\times k_f}$, $g$ is the number of channel groups, $k_f$ is the side length of the spatial filtering window, and $\operatorname{BN}$ denotes Batch Normalization. In this work, we set $g=8$ and $k_f=3$.

Then, we divide the input feature $\mathbf{F}$ into $g$ channel groups, and denote the $i$th feature channel group as $\mathbf{F}^{(i)}$, where $i \in \{1, 2, \dots, g\}$. At any spatial position $\mathbf{v}$, the low-frequency smooth component of group $i$ is computed through a dynamic filtering operation within the group:
\begin{equation}
\mathbf{F}_{L}^{(i)}(\mathbf{v})
=
\sum_{\Delta\mathbf{v}\in\Omega}
\mathbf{K}_{\mathrm{low}}^{(i)}(\Delta\mathbf{v})\,
\mathbf{F}^{(i)}(\mathbf{v}+\Delta\mathbf{v}),
\end{equation}
where $\Omega=\left\{\Delta \mathbf{v} \mid \Delta \mathbf{v} \in\left[-\left\lfloor k_f / 2\right\rfloor,\left\lfloor k_f / 2\right\rfloor\right]^2\right\}$ is the set of offset coordinates in the local spatial neighborhood.

After concatenating the smooth components of all channel groups along the channel dimension, we obtain the complete low-frequency feature $\mathbf{F}_{L}$. Meanwhile, the high-frequency residual signal $\mathbf{F}_{H}$ is obtained by subtracting the low-frequency smooth component from the input feature:
\begin{equation}
    \mathbf{F}_{H}=\mathbf{F}-\mathbf{F}_{L},
\end{equation}
In the above decomposition, $\mathbf{F}_{L}$ represents a locally weighted smooth base, whereas $\mathbf{F}_{H}$ characterizes spatial variations relative to this base. Here, low and high frequencies describe the spatial variation characteristics of learned features and do not directly correspond to independent SAR scattering mechanisms. Because the high frequency residual may contain responses associated with boundaries, textures, and speckle simultaneously, the subsequent cross-frequency experts and routing mechanism further model the need to preserve, suppress, or transform them in the target optical domain.
%

\subsubsection{Hierarchical Mixture of Experts Model}
To address the one-to-many correspondence between SAR frequency responses and optical texture frequencies, we propose a hierarchical mixture of experts model that separately models cross-frequency path selection and local pattern selection within each path. At each spatial location, Macro Cross-Frequency MoE uses prior-guided features to compute path weights separately within the low- and high-frequency groups. These weights control how much the transformations that preserve or change frequency contribute to feature reconstruction. Micro Intra Group MoE introduces Top-$k$ sparse routing within each path and selects the transformation function more suitable for the current semantics and local appearance from $K$ parameter-independent sub-experts. Through this hierarchical design, the model combines the results of local transformations across frequency mapping directions to account for both smooth structures in regions such as water surfaces and bare land and detailed features such as vegetation canopies and building edges.

\begin{figure}[t]
    \centering
    \includegraphics[width=\textwidth]{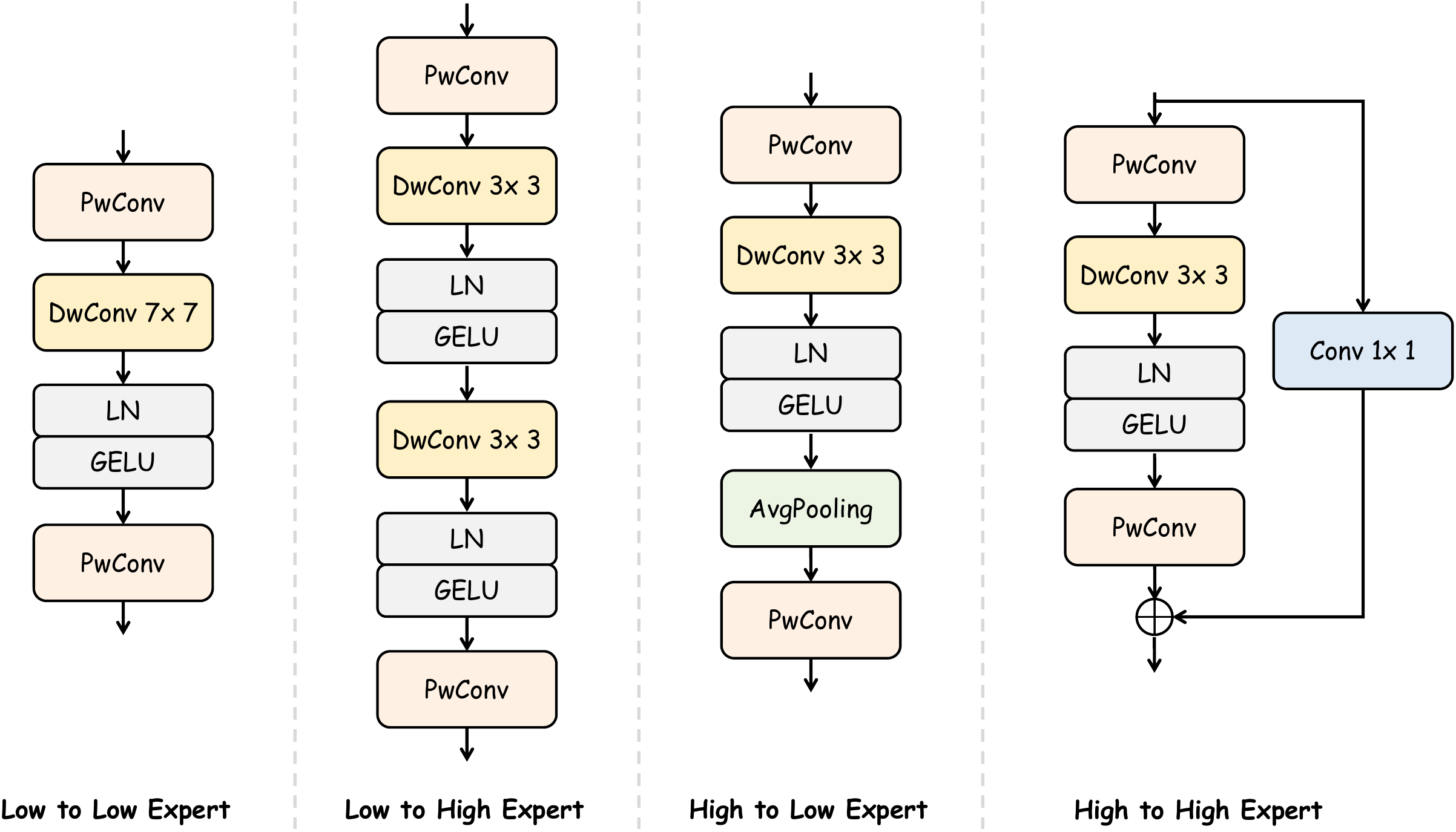}
    \caption{Structures of the four heterogeneous cross-frequency experts. From left to right, the frequency mappings are low to low (L2L), low to high (L2H), high to low (H2L), and high to high (H2H). L2L uses a $7\times7$ depthwise convolution, L2H employs two successive $3\times3$ depthwise convolution units, H2L incorporates average pooling, and H2H adopts a residual structure with a $1\times1$ projection shortcut. These designs provide inductive biases for smooth structure preservation, texture generation, high frequency suppression, and boundary preservation, respectively. PwConv, DwConv, and LN denote pointwise convolution, depthwise convolution, and layer normalization.}
    \label{fig:heterogeneous-experts}
\end{figure}

To this end, we design four independent cross-frequency expert groups $\{\mathcal{E}_{p}\}_{p\in\mathcal{P}}$, where the path set $\mathcal{P}=\{\mathrm{L2L},\mathrm{L2H},\mathrm{H2L},\mathrm{H2H}\}$ corresponds to low to low, low to high, high to low, and high to high mapping, respectively. We construct heterogeneous expert groups according to combinations of input frequency and target frequency, and inject each group with structural bias consistent with its conversion target. Each expert group further contains $K$ sub-experts with the same architecture but independent parameters, used to capture diverse semantic patterns under the same frequency mapping direction. The four heterogeneous expert structures are shown in Fig.~\ref{fig:heterogeneous-experts}.

To combine these experts, the CF-MoE module uses hierarchical MoE routing. It computes routing weights from prior-guided features, and each sub-expert transforms the corresponding frequency component of the current decoder features. This design allows expert branches to retain generation content in current decoder features, while making the router rely on more stable SAR structural priors, thereby reducing the interference of unstable generated textures and speckle residuals on gating weights. Specifically, the low-frequency and high-frequency features entering cross-frequency experts come from the dynamic frequency decomposition of the current input $\mathbf{F}$, namely $\mathbf{F}_{L}$ and $\mathbf{F}_{H}$. The low-frequency and high-frequency features entering the router are obtained by applying the same dynamic frequency decomposition to the prior guided feature $\mathbf{F}_{\mathrm{pg}}^{(r)}$ modulated by PGRM, and are denoted as $\mathbf{R}_{L}^{(r)}$ and $\mathbf{R}_{H}^{(r)}$, respectively. At the Macro Cross-Frequency MoE router layer, two dense routers $\rho_L$ and $\rho_H$ predict path level fusion weights according to $\mathbf{R}_{L}^{(r)}$ and $\mathbf{R}_{H}^{(r)}$, while the corresponding experts still perform cross-frequency transformations on $\mathbf{F}_{L}$ and $\mathbf{F}_{H}$. The final output is computed as:
\begin{align}
\mathbf{Y}_{\mathrm{moe}}
&=
\sum_{x\in\{L,H\}}
\rho_{L2x}\left(\mathbf{R}_{L}^{(r)}\right)
\odot
\mathcal{E}_{L2x}\left(\mathbf{F}_{L};\mathbf{R}_{L}^{(r)}\right)
+
\sum_{x\in\{L,H\}}
\rho_{H2x}\left(\mathbf{R}_{H}^{(r)}\right)
\odot
\mathcal{E}_{H2x}\left(\mathbf{F}_{H};\mathbf{R}_{H}^{(r)}\right),
\end{align}
where $\mathcal{E}_{L2x}(\cdot;\cdot)$ and $\mathcal{E}_{H2x}(\cdot;\cdot)$ denote the outputs of the corresponding cross-frequency expert groups, and $x\in\{L,H\}$ denotes the target frequency. Both $\rho_L$ and $\rho_H$ consist of $3\times3$ depthwise convolution, $1\times1$ convolution, and Softmax along the path dimension. Thus, $\rho_{L2L}(\mathbf{R}_{L}^{(r)})$ and $\rho_{L2H}(\mathbf{R}_{L}^{(r)})$ correspond to the dense fusion weights of L2L and L2H, while $\rho_{H2L}(\mathbf{R}_{H}^{(r)})$ and $\rho_{H2H}(\mathbf{R}_{H}^{(r)})$ correspond to those of H2L and H2H, respectively.

Within each cross-frequency expert group $\mathcal{E}_{p}$, we further introduce a Micro Intra Group MoE layer. This layer is implemented as a sparse router based on a Top-$k$ gating mechanism, and selects the most relevant local transformation branches from $K$ parameter-independent sub-experts. Consistent with macro routing, intra group gating is also produced by the frequency components of PGRM modulated features, while the sub-experts themselves operate on the frequency components of the current feature. Aggregation within each group is formulated as:
\begin{equation}
\label{eq:micro-moe}
\mathcal{E}_{p}\!\left(\mathbf{F}_{s(p)};\mathbf{R}_{s(p)}^{(r)}\right)
=\sum_{j\in\mathcal{S}_{p}}
\eta_{p,j}\!\left(\mathbf{R}_{s(p)}^{(r)}\right)
\odot E_{p,j}\!\left(\mathbf{F}_{s(p)}\right),
\end{equation}
where $p\in\mathcal{P}$ and $s(p)$ is the source frequency; $\mathcal{S}_{p}$ and $\eta_{p,j}$ denote the index set of active sub-experts and the gating weights at each position, respectively, while $E_{p,j}$ represents a sub-expert and $\mathcal{E}_{p}$ is the group output. Through dense fusion across groups and sparse selection within groups, CF-MoE simultaneously preserves the global complementarity of cross-frequency paths and fine-grained adaptability inside each path. 

The above cross-frequency experts rely on local convolution and sparse routing to perform frequency transformation, making it difficult to fully model global dependencies across channels. Therefore, we add a shared expert $S$ to each CF-MoE module. It acts directly on the feature $\mathbf{F}$ and provides unified context enhancement through the channel dimension Transposed Self Attention (T-SA) structure~\citep{zamir2022restormer}. Denote the shared expert output as:
\begin{equation}
\mathbf{F}_{\mathrm{sh}}
=
S\left(\mathbf{F}\right)
=
\operatorname{TSA}
\left(\mathbf{F}\right).
\end{equation}
Finally, CF-MoE first applies a $1\times1$ projection to the aggregated result of routed experts, and then fuses it with the shared expert output through a residual connection:
\begin{equation}
\mathbf{Y}
=
\operatorname{Conv}_{1 \times 1}
\left(
\mathbf{Y}_{\mathrm{moe}}
\right)
+
\mathbf{F}_{\mathrm{sh}}.
\end{equation}

\subsection{Relational Perceptual Consistency Loss}
\begin{figure}[t]
    \centering
    \includegraphics[width=\textwidth]{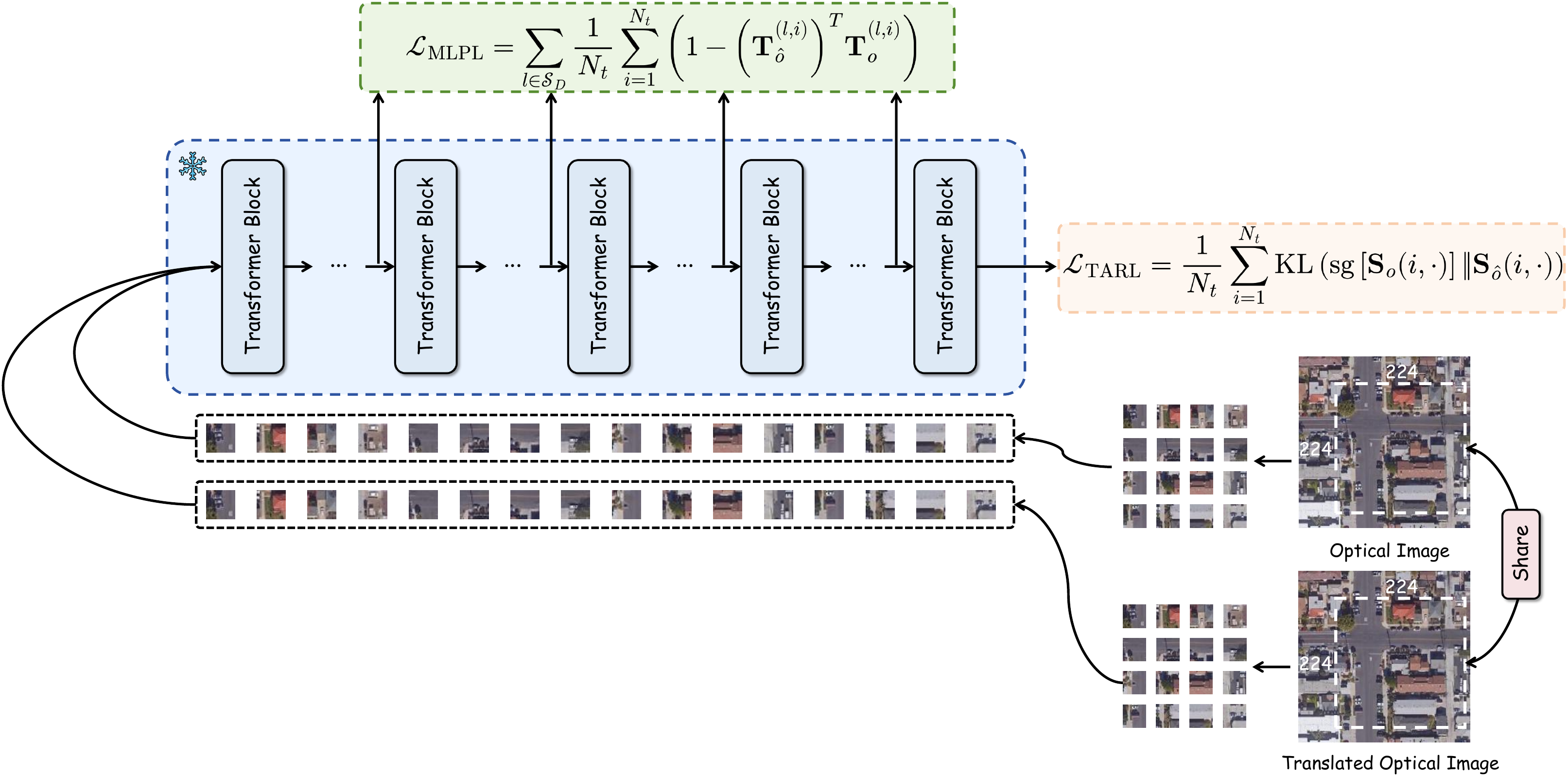}
    \caption{Pipeline of the Relational Perceptual Consistency Loss. Generated and ground-truth optical images are processed by a shared DINO encoder to extract features. The Multi-Level Perceptual Loss (MLPL) and Topology-Aware Relational Loss (TARL) constrain consistency in local content and relations among tokens, respectively.}
    \label{fig:rpcl}
\end{figure}

CF-MoE increases the flexibility of local frequency transformations through content adaptive cross-frequency routing, but existing training objectives still lack explicit perceptual and relational constraints at the output. A pixel reconstruction loss alone tends to produce averaged appearances, whereas an adversarial loss can enhance texture realism but may generate local details inconsistent with the scene layout. To address this issue, we introduce a Relational Perceptual Consistency Loss (RPCL), which uses a frozen pretrained DINO encoder~\citep{simeoni2025dinov3} to provide multi-level perceptual supervision and constrains nonlocal structures through token self-similarity relations, allowing the generated results to maintain cross-region relational consistency while restoring local optical appearance. The overall pipeline is illustrated in Fig.~\ref{fig:rpcl}.

To match the pretrained input scale of DINO, in each training iteration we apply the same random crop transformation $T_{\omega}(\cdot)$ to the generated image $\hat{\mathbf{o}}$ and the ground-truth optical image $\mathbf{o}$, obtaining paired image patches of size $224\times224$. We then feed both patches into the frozen DINO encoder. RPCL first introduces a Multi-Level Perceptual Loss (MLPL), which constrains local content consistency between generated and real images at multiple semantic levels. For MLPL, we extract spatial token features from the layer set $\mathcal{S}_{D}=\{3,6,9,11\}$. MLPL minimizes the cosine distance between token features at the same spatial position:
\begin{equation}
\mathcal{L}_{\mathrm{MLPL}}
=
\sum_{l\in\mathcal{S}_{D}}
\frac{1}{N_t}
\sum_{i=1}^{N_t}
\left(
1-
\left(\bar{\mathbf{T}}_{\hat{o}}^{(l,i)}\right)^{T}
\bar{\mathbf{T}}_{o}^{(l,i)}
\right),
\end{equation}
where $\bar{\mathbf{T}}_{\hat{o}}^{(l)}$ and $\bar{\mathbf{T}}_{o}^{(l)}$ denote normalized token features of the generated and real images at layer $l$, respectively, and $N_t$ denotes the number of spatial tokens at that layer.

To complement the position level constraint of MLPL, RPCL further introduces a Topology-Aware Relational Loss (TARL) to reduce the influence of slight registration errors on the supervision signal. Unlike MLPL, TARL does not use the multi-layer features in $\mathcal{S}_{D}$ for position wise matching. Instead, it only selects the deepest DINO token features to construct a relation graph, and computes the self affinity distribution between each token and all other tokens. Given the normalized token features $\bar{\mathbf{T}}$, we mask self-connections to prevent diagonal responses from dominating the relational distribution and apply Softmax along the spatial dimension, yielding a probability distribution $\mathbf{S}$ that characterizes the relative topological relationships among scene objects:

\begin{equation}
\mathbf{S}(i,j)= \begin{cases}\frac{\exp \left(\bar{\mathbf{T}}_i^T \bar{\mathbf{T}}_j / \tau_t\right)}{\sum_{k \neq i} \exp \left(\bar{\mathbf{T}}_i^T \bar{\mathbf{T}}_k / \tau_t\right)}, & i \neq j \\ 0, & i=j\end{cases},
\end{equation}
where $\tau_t$ is a temperature hyperparameter that controls the smoothness of the relation distribution. Based on this, TARL minimizes the Kullback--Leibler (KL) divergence between the relation distribution of the generated image and that of the real image. Here, $N_t$ denotes the number of spatial tokens at the deepest layer:
\begin{equation}
\mathcal{L}_{\mathrm{TARL}}
=
\frac{1}{N_t}
\sum_{i=1}^{N_t}
\operatorname{KL}
\left(
\operatorname{sg}\left[\mathbf{S}_{o}(i,\cdot)\right]
\parallel
\mathbf{S}_{\hat{o}}(i,\cdot)
\right),
\end{equation}
where $\operatorname{sg}[\cdot]$ denotes the Stop Gradient operation, which treats the relation distribution of the real image as a fixed supervision signal.

Finally, RPCL combines local perceptual constraints with topological relational constraints, and its total loss is defined as:
\begin{equation}
    \mathcal{L}_{\mathrm{RPCL}} = \mathcal{L}_{\mathrm{MLPL}} + \mathcal{L}_{\mathrm{TARL}}
\end{equation}

\subsection{Training Objectives}
To optimize CFMoE-GAN end-to-end, we construct training objectives from four aspects: expert routing, pixel reconstruction, adversarial distribution matching, and relational perceptual alignment. Specifically, the Hierarchical Expert Variance (HEV) loss is used to alleviate routing collapse in CF-MoE, the $L_1$ loss constrains pixel-level consistency between generated images and ground-truth optical images, the conditional GAN loss improves realism of generated results, and the RPCL loss preserves perceptual semantics and topological consistency in cross-modal supervision. The loss terms are defined as follows.

During training, we introduce a hierarchical expert variance loss to constrain routing usage in CF-MoE modules. Given any usage vector, its Squared Coefficient of Variation is:
\begin{equation}
CV^2(\mathbf{a})
=
\frac{
\frac{1}{M}\sum_{i=1}^{M}(a_i-\bar{a})^2
}{
(\bar{a}+\epsilon)^2
},
\quad
\bar{a}=\frac{1}{M}\sum_{i=1}^{M}a_i,
\end{equation}
where $\mathbf{a}\in\mathbb{R}^{M}$ denotes the average usage vector of $M$ routing branches, $a_i$ denotes the $i$th component, $\bar{a}$ denotes the mean of $\mathbf{a}$, and $\epsilon$ is a stability term that avoids division by zero. This measure penalizes excessive imbalance in the usage distribution, reducing the risk of routing collapse in sparse mixture of experts models.

The macro-level expert balancing constraint is defined as:
\begin{equation}
\mathcal{L}_{\mathrm{EV}}^{\mathrm{macro}}
=
\frac{1}{2N_{\mathrm{moe}}}
\sum_{l=1}^{N_{\mathrm{moe}}}
\left[
CV^2(\mathbf{u}_{l}^{\mathrm{low}})
+CV^2(\mathbf{u}_{l}^{\mathrm{high}})
\right],
\end{equation}
where $N_{\mathrm{moe}}$ denotes the number of CF-MoE modules, and $\mathbf{u}_{l}^{\mathrm{low}}$ and $\mathbf{u}_{l}^{\mathrm{high}}$ denote the average macro routing path usage rates of the $l$th CF-MoE module under the low- and high-frequency input branches, respectively. This term constrains the overall usage frequency of different cross-frequency paths and prevents specific paths from remaining inactive for a long time in early training.

The micro-level intra group expert balancing constraint is defined as:
\begin{equation}
\mathcal{L}_{\mathrm{EV}}^{\mathrm{micro}}
=
\frac{1}{N_{\mathrm{moe}}|\mathcal{P}|}
\sum_{l=1}^{N_{\mathrm{moe}}}
\sum_{p\in\mathcal{P}}
CV^2(\mathbf{v}_{l}^{p}),
\end{equation}
where $\mathcal{P}=\{\mathrm{L2L},\mathrm{L2H},\mathrm{H2L},\mathrm{H2H}\}$ denotes the cross-frequency path set, and $\mathbf{v}_{l}^{p}\in\mathbb{R}^{K}$ denotes the average usage vector of the $K$ sub-experts within path $p$ in the $l$th CF-MoE module. This term constrains sub-expert allocation within the same path and reduces excessive selection of a small number of experts within a group.

The complete hierarchical expert variance loss is:
\begin{equation}
\mathcal{L}_{\mathrm{HEV}}
=
\mathcal{L}_{\mathrm{EV}}^{\mathrm{macro}}
+\mathcal{L}_{\mathrm{EV}}^{\mathrm{micro}}.
\end{equation}
The HEV loss only constrains the variance of average usage rates along the batch dimension and does not force uniform allocation at the pixel-level. Therefore, the content adaptive property of the expert network is preserved.

The pixel-level reconstruction loss is defined as:
\begin{equation}
\mathcal{L}_{1}
=
\mathbb{E}_{(\mathbf{s},\mathbf{o})}
\left[
\left\|G_{\theta}(\mathbf{s})-\mathbf{o}\right\|_{1}
\right],
\end{equation}
where $(\mathbf{s},\mathbf{o})$ denotes a paired SAR image and ground-truth optical image, $G_{\theta}$ denotes the generator, and $G_{\theta}(\mathbf{s})$ denotes the optical image generated from the SAR input. This term directly constrains the overall consistency between generated images and ground-truth optical images in pixel space.

The adversarial objective of the conditional GAN is defined as:
\begin{equation}
\begin{aligned}
\min_{G_{\theta}}\max_{D_{\phi}}
\mathcal{L}_{\mathrm{GAN}}(G_{\theta},D_{\phi})
=
\mathbb{E}_{(\mathbf{s},\mathbf{o})}
\left[
\log D_{\phi}(\mathbf{s},\mathbf{o})
\right] 
+
\mathbb{E}_{\mathbf{s}}
\left[
\log
\left(
1-D_{\phi}
\left(\mathbf{s},G_{\theta}(\mathbf{s})\right)
\right)
\right],
\end{aligned}
\end{equation}
where $D_{\phi}$ denotes the conditional discriminator, whose input is a SAR--optical image pair and whose output is the probability that the pair comes from the real distribution. $(\mathbf{s},\mathbf{o})$ denotes a real sample pair, and $(\mathbf{s},G_{\theta}(\mathbf{s}))$ denotes a generated sample pair. 

Finally, the joint training objective is:

\begin{equation}
\mathcal{L} =\min _{G_\theta} \max _{D_\phi} \mathcal{L}_{\mathrm{GAN}}\left(G_\theta, D_\phi\right)+\lambda_1 \mathcal{L}_1+\lambda_{\mathrm{HEV}} \mathcal{L}_{\mathrm{HEV}}+\lambda_{\mathrm{RPCL}} \mathcal{L}_{\mathrm{RPCL}}
\end{equation}
where $\lambda_{1}$, $\lambda_{\mathrm{HEV}}$, and $\lambda_{\mathrm{RPCL}}$ denote the weights of the reconstruction loss, hierarchical expert variance loss, and relational perceptual alignment loss, respectively.

\section{Experiments}\label{Experiments}
\subsection{Datasets}

To verify the effectiveness of the proposed method under different imaging conditions and scene types, we conduct experiments on three public paired SAR--optical datasets, including SAR2Opt~\citep{zhao2022comparative}, UNICORN~\citep{low2023multi}, and QXS--SAROPT~\citep{huang2021qxs}. These datasets differ substantially. SAR2Opt mainly covers land regions across multiple cities, UNICORN contains many small-scale targets, and QXS--SAROPT focuses on complex harbor and coastal scenes. Therefore, we use these three datasets to assess the image translation performance of the model under the training and test splits adopted in this study, considering three perspectives: urban structure recovery, fine-grained target preservation, and the generation of complex maritime scenes.

The SAR2Opt dataset~\citep{zhao2022comparative} contains 1,450 training image pairs and 627 testing image pairs. The data were collected from 10 cities in Asia, North America, Oceania, and Europe, with a time span from 2007 to 2013. The SAR images were acquired by the TerraSAR--X satellite with a spatial resolution of $1$ m, and the corresponding optical images were obtained from Google Earth Engine. Each SAR--optical image pair was cropped into registered patches of $600 \times 600$ pixels. Because this dataset covers buildings, roads, and land cover structures across multiple cities, we use it to evaluate the ability of the model to preserve geometric structures and recover optical textures in typical urban areas. To construct a validation set for hyperparameter tuning, we randomly shuffle the SAR--optical pairs from the entire dataset and hold out 300 pairs for validation. We verify from the pair identifiers that the training samples used for tuning, the validation samples, and the final test samples are pairwise disjoint.

The UNICORN dataset~\citep{low2023multi} contains 68,151 training image pairs and 21,260 validation image pairs. SAR images were acquired with HH polarization, and the optical side consists of monochrome electro optical (EO) images. All images have a spatial resolution of $0.4$ m, and the patch size is fixed to $256 \times 256$ pixels. Considering computational cost and graphics processing unit (GPU) memory limits, we randomly select 2,045 image pairs from the original training subset to train the model and draw two sets of 638 pairs from the original validation subset for hyperparameter tuning and final testing, respectively. The sample identifiers in the tuning and final test sets do not overlap. Unlike common large scene datasets, UNICORN contains many small-scale targets, whose sizes are usually around $20 \times 20$ pixels. This requires the model to preserve local structures under strong scattering, weak texture, and small target scales. We use this dataset to test the modeling ability of the method for small targets and fine-grained structures.

The QXS--SAROPT dataset~\citep{huang2021qxs} contains 20,000 SAR and EO image patches. The SAR images were acquired by the Gaofen--3 satellite, and the EO images were obtained from Google Earth. The SAR images in this dataset use a single polarization imaging mode, while the EO images are RGB images with three channels, covering several typical harbor cities. Each patch has a size of $256 \times 256$ pixels and a ground sampling distance of $1$ m. Given the computational cost and GPU memory limits, we select 3,600 of the 20,000 image pairs in QXS--SAROPT for model training, 800 for hyperparameter tuning, and 800 for final testing. To reduce spatial dependence across subsets, we identify overlapping neighboring patches by matching pixels along the edges and at the corners of the SAR and optical patches. Patches that overlap directly or indirectly are grouped together, and all samples in each group are assigned to the same subset. This ensures that the training, validation, and test sets share no spatial overlap. Because harbor areas contain complex targets such as ships, water bodies, coastlines, buildings, and artificial facilities, QXS--SAROPT provides a more challenging maritime scene test environment for S2OIT.

\subsection{Implementation Details and Evaluation Metrics}
To ensure fair comparison among different methods, all experiments use the same data splits, preprocessing pipeline, and evaluation protocol.
Both SAR inputs and optical targets are represented using three channels; images with a single channel are converted by replicating the same grayscale channel, whereas those already stored in RGB format retain their original three-channel representation. During training, paired images are first resized to $286\times286$ and then randomly cropped to $256\times256$ at identical spatial locations; at test time, all images are resized to $256\times256$ without random cropping. After spatial preprocessing, we normalize the 8-bit pixel value $I$ in each channel using $\widetilde{I}=(I/255-0.5)/0.5$ to obtain values in $[-1,1]$, with identical normalization parameters applied during training and testing.
The batch size is set to 4 during training. CFMoE-GAN is trained with a batch size of 4 for a total of 300 epochs, with the initial learning rate $2\times10^{-4}$ held constant for the first 200 epochs and then decayed linearly to 0 over the final 100 epochs. Network parameters are updated by the Adam optimizer, with momentum parameters $\beta_1=0.5$ and $\beta_2=0.999$. To stabilize adversarial training, the generator learning rate is set to $2\times10^{-4}$, and the discriminator learning rate follows the TTUR strategy~\citep{heusel2017gans} and is set to 0.5 times the generator learning rate. The patch size of the generator backbone is 4, and the embedding dimension is 96. Each cross-frequency path in CF-MoE contains $K=8$ sub-experts with independent parameters, and routing within each group selects the Top-$k$ ($k=2$) sub-experts at each spatial location for weighted aggregation. Across all four sub-expert types (L2L, L2H, H2L, and H2H), the input, intermediate features of the main branch, and output have the same number of channels; the depthwise convolutions and $1\times1$ pointwise convolutions in that branch also preserve this dimension. At the decoder stages with resolutions of $1/16$, $1/8$, and $1/4$, the channel counts are $C=384$, $192$, and $96$, respectively. By default, RPCL uses a frozen DINOv3 ViT-L/16 SAT encoder to leverage representations pretrained on remote sensing imagery. The validation set is used only for hyperparameter tuning, and final testing uses the generator weights saved at the last training epoch. All experiments are implemented with PyTorch 2.4.0 and accelerated on an NVIDIA RTX 4090 GPU with CUDA 11.8.

For quantitative evaluation, we use five complementary metrics to evaluate fidelity, perceptual quality, and spectral consistency between generated optical images and ground-truth optical images. Peak signal-to-noise ratio (PSNR) measures reconstruction accuracy at the pixel level. A higher value indicates less distortion between the generated and reference images, and the peak value is set to 255. Learned perceptual image patch similarity (LPIPS) and Deep Image Structure and Texture Similarity (DISTS) measure visual differences from deep perceptual features and structural texture similarity, respectively, where lower values indicate perceptual quality closer to real images. The spectral angle mapper (SAM) computes the angle between the three-channel vectors of the generated and reference images at corresponding pixels, averages these angles over the image, and reports the result in degrees. In the monochrome UNICORN reference images, the same grayscale value is replicated across all three channels. When both pixel vectors are nonzero, a smaller angle indicates that the generated vector is closer to the grayscale direction, where all channels have equal values. Visual information fidelity (VIF) measures how much visual information of the reference image is preserved in the generated image, where a higher value indicates more complete preservation of image details and structural information. All metrics are computed for each image in the test set and averaged as the final result.

\subsection{Comparison with state-of-the-art Approaches}
To verify the effectiveness of our method on S2OIT, we conduct systematic comparisons using quantitative metrics and qualitative visualization results. We select ten representative baselines. Six image translation models use adversarial learning (CycleGAN~\citep{zhu2017unpaired}, Pix2Pix~\citep{isola2017image}, CUT~\citep{park2020contrastive}, Parallel-GAN~\citep{wang2022sar}, StegoGAN~\citep{wu2024stegogan}, and PCGL-GAN~\citep{chen2026towards}). Four SAR-to-optical methods use diffusion models (CDSOIT~\citep{bai2023conditional}, E3Diff~\citep{qin2024efficient}, cBBDM~\citep{kim2025conditional}, and CRDRS~\citep{zhang2026conditional}). To ensure fair comparison, all methods are trained and evaluated on the same data splits, input resolution, and test sets. In the comparative experiments, each baseline uses the best experimental configuration and the corresponding number of training epochs reported in its original paper, including the optimizer, learning rate and its schedule, loss weights, and other parameters specific to the method. All methods have completed their respective training schedules and reached convergence. For CycleGAN, CUT, and StegoGAN, we modify only the data loading procedure to read samples in pairs according to the SAR--optical correspondence, thereby standardizing sample matching and reducing input differences arising from different sample combinations. Their architectures, original loss functions, and loss weights remain unchanged, and no paired reconstruction loss is added; each method retains its original unpaired training objective. All diffusion methods take SAR images as conditional inputs and follow their original settings for diffusion steps, sampling steps, and loss weights. Finally, PSNR, LPIPS, DISTS, SAM, and VIF are computed on the same test sets for all methods.

\begin{table}[t]
    \centering
    \small
    \caption{Quantitative comparison on the SAR2Opt dataset. The best results are marked in bold, and the second best results are underlined.
}
    \label{tab:sar2opt-comparison}
    \begin{tabular}{lccccc}
        \toprule
        Method & PSNR $\uparrow$ & LPIPS $\downarrow$ & DISTS $\downarrow$ & SAM $\downarrow$ & VIF $\uparrow$ \\
        \midrule
        CycleGAN~\citep{zhu2017unpaired} & 15.3231 & 0.5273 & 0.3195 & 6.6463 & 0.0130 \\
        Pix2Pix~\citep{isola2017image} & 16.1586 & 0.5304 & 0.3142 & 6.0408 & 0.0149 \\
        CUT~\citep{park2020contrastive} & 15.0931 & 0.5300 & 0.3150 & 6.6918 & 0.0118 \\
        Parallel-GAN~\citep{wang2022sar} & 17.8276 & 0.4240 & \underline{0.2754} & 4.6659 & 0.0236 \\
        StegoGAN~\citep{wu2024stegogan} & 14.8725 & 0.5235 & 0.3310 & 6.9335 & 0.0124 \\
        PCGL-GAN~\citep{chen2026towards} & 15.3323 & 0.5291 & 0.3319 & 7.0344 & 0.0134 \\
        CDSOIT~\citep{bai2023conditional} & 14.1480 & 0.5740 & 0.3618 & 6.1553 & \underline{0.0300} \\
        E3Diff~\citep{qin2024efficient} & 17.7537 & 0.4756 & 0.2885 & 6.2782 & 0.0210 \\
        cBBDM~\citep{kim2025conditional} & 17.9191 & \underline{0.4237} & 0.2929 & 4.6771 & 0.0249 \\
        CRDRS~\citep{zhang2026conditional} & \underline{18.3232} & 0.4657 & 0.3202 & \underline{4.5355} & \underline{0.0300} \\
        Ours & \textbf{18.3542} & \textbf{0.3755} & \textbf{0.2547} & \textbf{4.4986} & \textbf{0.0306} \\
        \bottomrule
    \end{tabular}
\end{table}

\subsubsection{Experimental analysis on SAR2Opt dataset}

SAR2Opt is the main dataset for evaluating S2OIT ability in urban areas.
The results in Table~\ref{tab:sar2opt-comparison} show that CFMoE-GAN achieves the best performance on all five metrics. Its LPIPS and DISTS values are $0.3755$ and $0.2547$, respectively, compared with the next best values of $0.4237$ for cBBDM and $0.2754$ for Parallel-GAN. Relative to CRDRS, our method lowers LPIPS by $0.0902$ and DISTS by $0.0655$, indicating that its outputs are closer to the reference optical images in perceptual content, structure, and texture. For pixel reconstruction, our method achieves a PSNR of $18.3542$ , slightly above the $18.3232$ obtained by CRDRS. SAM is $4.4986$, below the $4.5355$ obtained by CRDRS, while VIF is $0.0306$, slightly above the $0.0300$ shared by CRDRS and CDSOIT. These results indicate that our method reduces perceptual differences and discrepancies in structure and texture between the generated and reference images while maintaining comparable pixel reconstruction accuracy.

\begin{figure}[t]
    \centering
    \includegraphics[width=\textwidth]{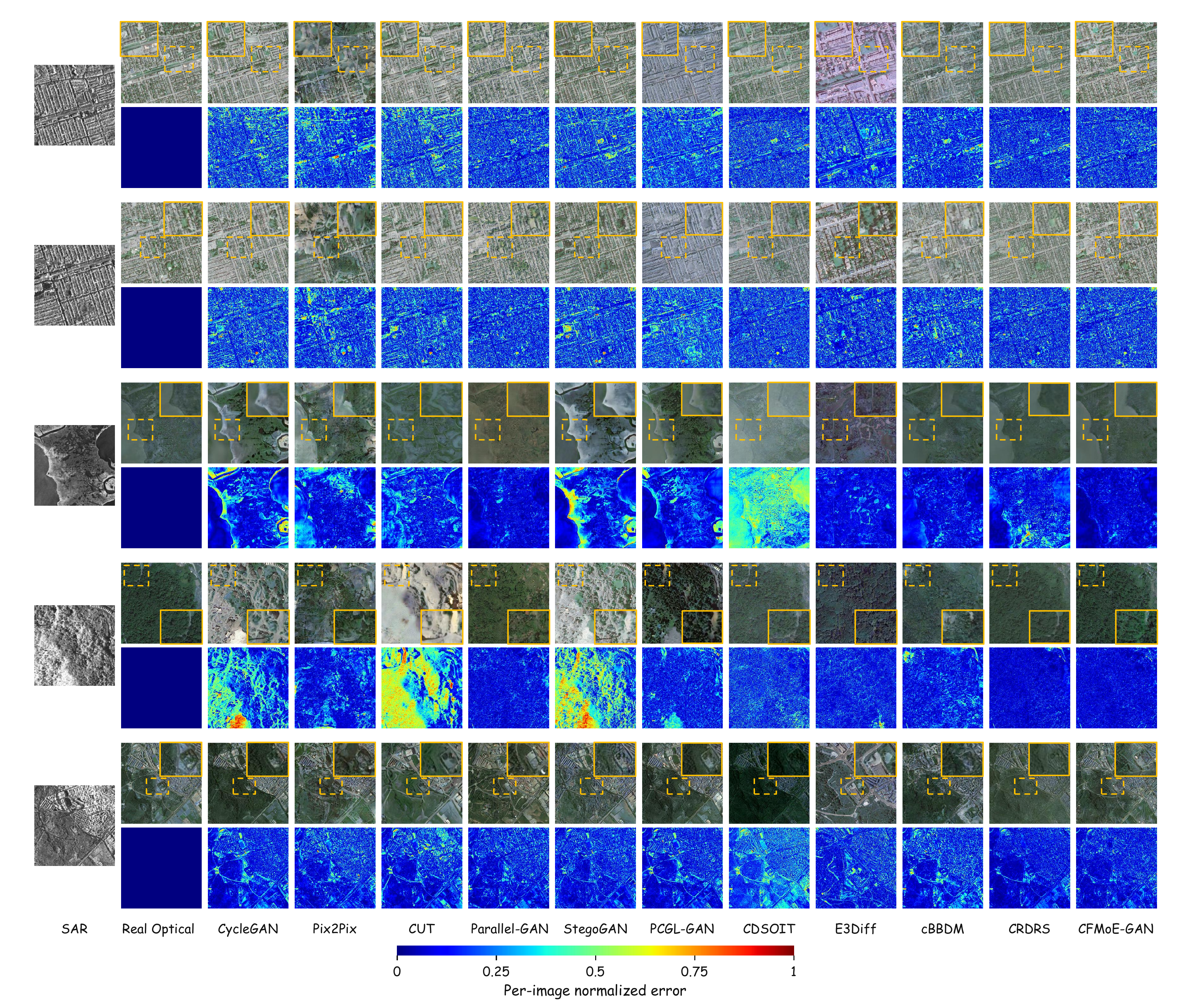}
    \caption{Qualitative comparison on the SAR2Opt dataset. Dashed boxes mark local regions, and solid boxes show the corresponding magnified views. The second row of each group shows the difference map between the generated and reference images. The color scale indicates the error normalized separately for each image.}
    \label{fig:sar2opt-vis}
\end{figure}

Fig.~\ref{fig:sar2opt-vis} compares the outputs of the methods in regions containing urban structures, shorelines, and vegetation. CycleGAN, Pix2Pix, and CUT generally recover the layout of urban blocks, although some magnified regions show blurred boundaries or local color shifts. Parallel-GAN and StegoGAN preserve some structures, but narrow roads and vegetation textures are still smoothed. PCGL-GAN reproduces the overall scene layout, but the colors and local textures differ from the references in some samples. Among the diffusion methods, CDSOIT and E3Diff exhibit color instability in some scenes. cBBDM and CRDRS retain the overall contours well, although their local textures are still smoothed. Our method produces structures and textures that more closely match the references in the urban grids, shoreline contours, and vegetation shown. The difference maps depict the residual distribution around local boundaries and within textured regions.

\subsubsection{Experimental analysis on UNICORN dataset}

The UNICORN dataset is suitable for assessing how well models preserve small targets, narrow linear structures, and regions with weak texture.
Table~\ref{tab:unicorn-comparison} shows that CFMoE-GAN achieves a PSNR of $21.9403$ , which is $0.9416$  above the next best method, cBBDM. Its LPIPS and DISTS values of $0.3236$ and $0.2503$ are both below cBBDM's values of $0.3389$ and $0.2570$, respectively. CRDRS achieves a VIF of $0.0529$, close to the $0.0539$ obtained by our method, indicating that both preserve much of the visual information in the reference images. In the auxiliary evaluation of achromatic consistency, our method obtains a SAM of $0.5344$, below the next best value of $0.6401$ obtained by CUT.

\begin{figure}[t]
    \centering
    \includegraphics[width=\textwidth]{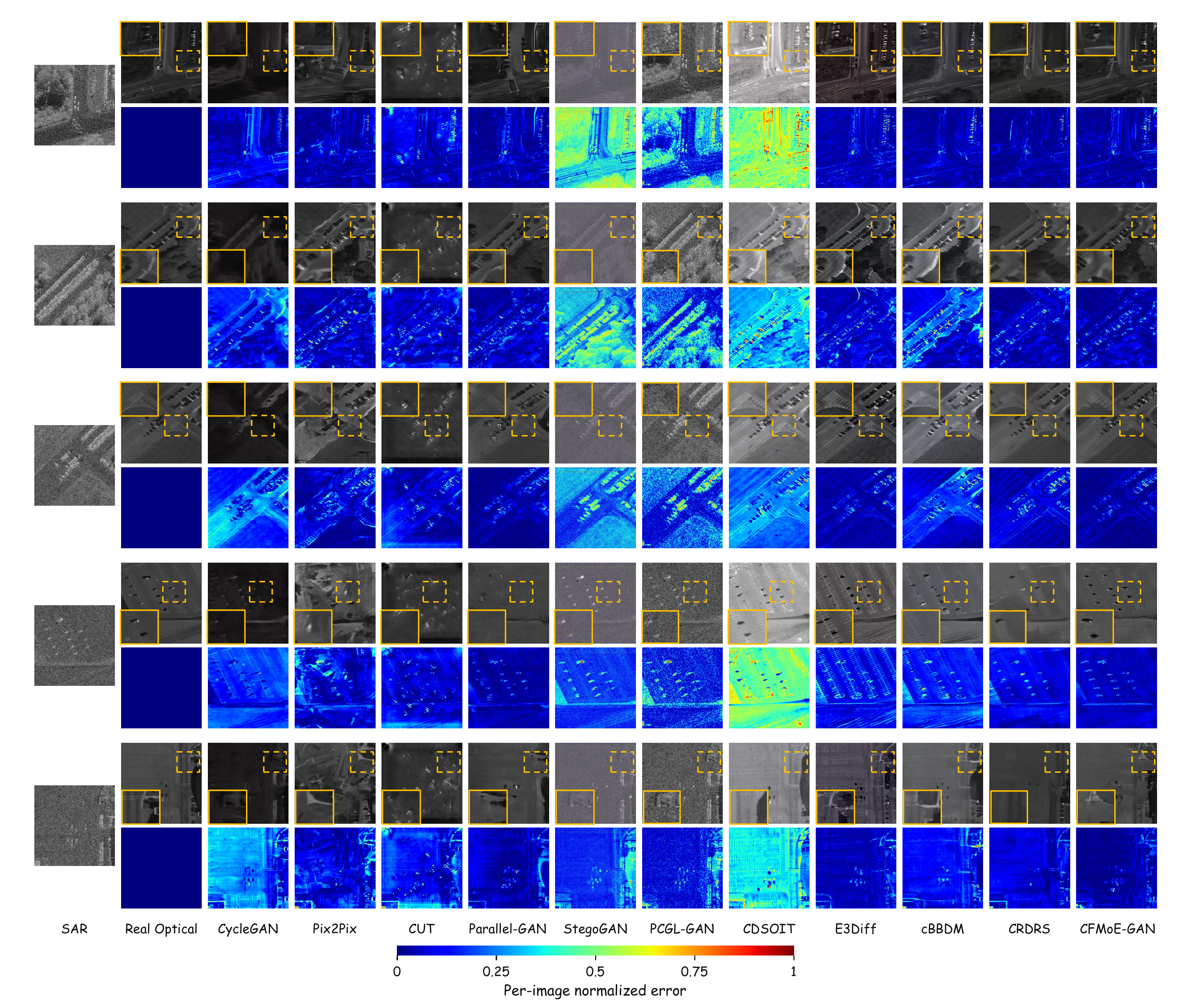}
    \caption{Qualitative comparison on the UNICORN dataset. Dashed boxes mark local regions, and solid boxes show the corresponding magnified views. The second row of each group shows the difference map between the generated and reference images. The color scale indicates the error normalized separately for each image.}
    \label{fig:unicorn-vis}
\end{figure}

Fig.~\ref{fig:unicorn-vis} also illustrates how the methods recover local targets and fine structures. CycleGAN and Pix2Pix tend to attenuate small targets in some samples. CUT and Parallel-GAN preserve some contours but lose local contrast and detail. StegoGAN produces visible stripes, whereas PCGL-GAN retains considerable noise-like texture in the examples shown, making targets and their backgrounds harder to distinguish. CDSOIT recovers some scene structure, but the overall brightness differs from that of the reference.
E3Diff, cBBDM, and CRDRS yield scene layouts closer to the reference. CRDRS preserves more complete road and site contours, although some small targets and narrow structures remain smoothed. Our method retains clearer local structures along the road boundaries, within the site blocks, and around the small targets shown, consistent with its lower LPIPS and DISTS scores.

\begin{table}[t]
    \centering
    \small
    \begin{threeparttable}
    \caption{Quantitative comparison on the UNICORN dataset. The best results are marked in bold, and the second best results are underlined.
}
    \label{tab:unicorn-comparison}
    \begin{tabular}{lccccc}
        \toprule
        Method & PSNR $\uparrow$ & LPIPS $\downarrow$ & DISTS $\downarrow$ & SAM\tnote{\textdagger} $\downarrow$ & VIF $\uparrow$ \\
        \midrule
        CycleGAN~\citep{zhu2017unpaired} & 17.6520 & 0.5533 & 0.4010 & 2.1123 & 0.0363 \\
        Pix2Pix~\citep{isola2017image} & 19.7846 & 0.4645 & 0.3100 & 0.7687 & 0.0261 \\
        CUT~\citep{park2020contrastive} & 19.2072 & 0.5704 & 0.4134 & \underline{0.6401} & 0.0266 \\
        Parallel-GAN~\citep{wang2022sar} & 20.6161 & 0.4391 & 0.2983 & 0.6574 & 0.0334 \\
        StegoGAN~\citep{wu2024stegogan} & 14.8797 & 0.7484 & 0.6260 & 7.0159 & 0.0053 \\
        PCGL-GAN~\citep{chen2026towards} & 14.2711 & 0.8171 & 0.5042 & 0.6852 & 0.0064 \\
        CDSOIT~\citep{bai2023conditional} & 13.4116 & 0.4618 & 0.3112 & 1.8882 & 0.0403 \\
        E3Diff~\citep{qin2024efficient} & 20.0846 & 0.4190 & 0.2732 & 7.1810 & 0.0306 \\
        cBBDM~\citep{kim2025conditional} & \underline{20.9987} & \underline{0.3389} & \underline{0.2570} & 1.4600 & 0.0456 \\
        CRDRS~\citep{zhang2026conditional} & 20.7419 & 0.4314 & 0.2960 & 0.7656 & \underline{0.0529} \\
        Ours & \textbf{21.9403} & \textbf{0.3236} & \textbf{0.2503} & \textbf{0.5344} & \textbf{0.0539} \\
        \bottomrule
    \end{tabular}
    \begin{tablenotes}[flushleft]
        \footnotesize
        \item[\textdagger] For UNICORN's monochrome reference images, SAM serves only as an auxiliary measure of achromatic consistency in the three-channel outputs.
    \end{tablenotes}
    \end{threeparttable}
\end{table}

\subsubsection{Experimental analysis on QXS--SAROPT dataset}

Compared with the first two datasets, QXS--SAROPT places greater emphasis on evaluating the model's translation capability for large homogeneous regions and clear boundaries.
Table~\ref{tab:qxs-saropt-comparison} shows that our method achieves the best results among the compared approaches on PSNR, LPIPS, DISTS, and SAM.
Our method achieves a PSNR of $16.8068$ , which is $0.2827$  higher than that of the next best method, Parallel-GAN.
SAM is $6.7180$, which is $0.0739$ lower than that of the second-ranked CRDRS. These two results indicate improvements in pixel reconstruction accuracy and spectral direction consistency, respectively.
The gaps in perceptual metrics are smaller but consistent in direction. The LPIPS and DISTS of our method are $0.5064$ and $0.3291$, which are $0.0177$ and $0.0016$ lower, respectively, than those of cBBDM, the next best method, and also below the $0.5357$ and $0.3320$ obtained by CRDRS.
On VIF, cBBDM achieves the best value of $0.0255$, and our method ranks second at $0.0249$. Our method thus performs well on several reconstruction metrics, although its visual information fidelity is slightly below that of cBBDM.

\begin{figure}[t]
    \centering
    \includegraphics[width=\textwidth]{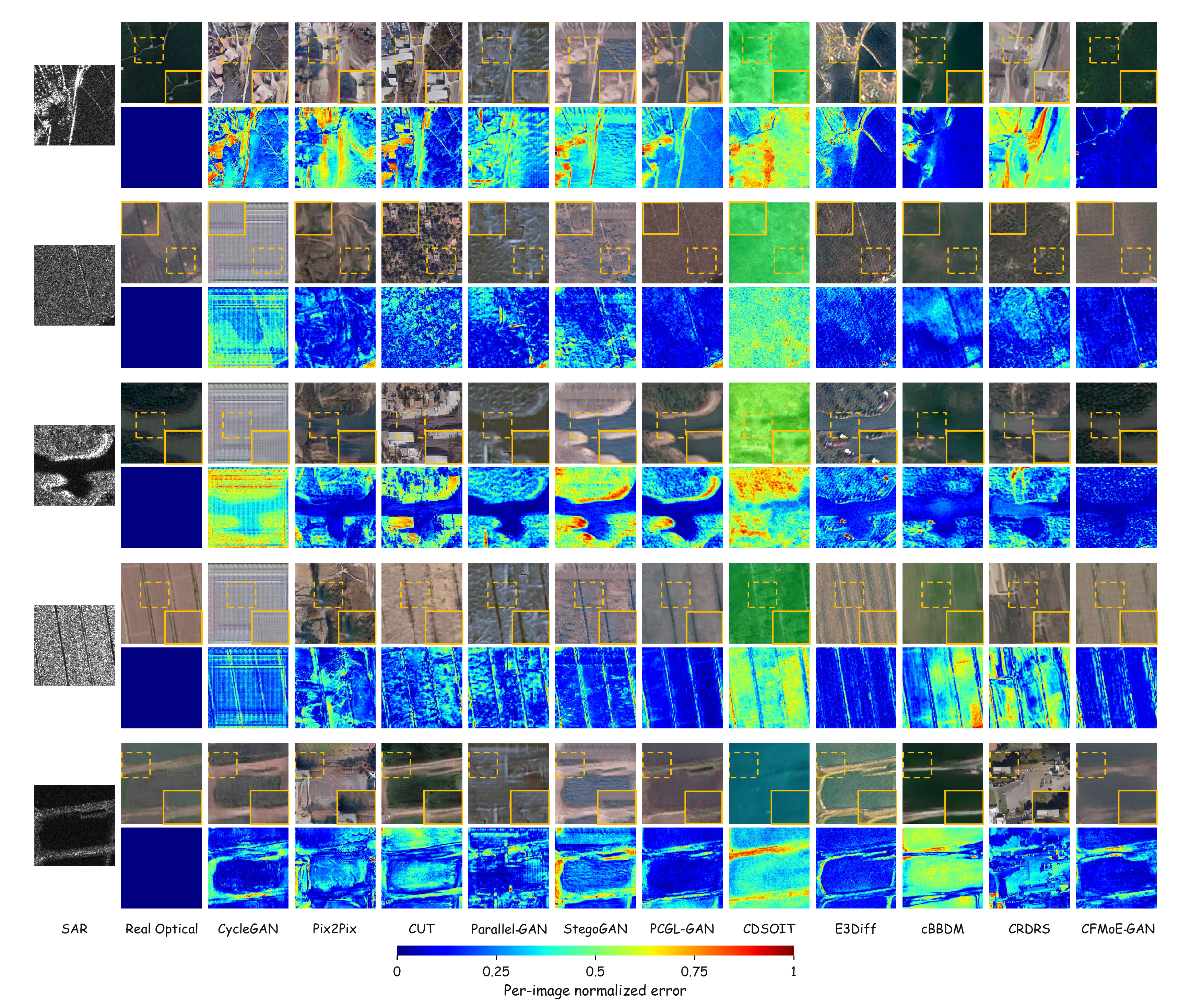}
    \caption{Qualitative comparison on the QXS--SAROPT dataset. Dashed boxes mark local regions, and solid boxes show the corresponding magnified views. The second row of each group shows the difference map between the generated and reference images. The color scale indicates the error normalized separately for each image.}
    \label{fig:qxs-saropt-vis}
\end{figure}

Fig.~\ref{fig:qxs-saropt-vis} shows the visual differences among methods in water, shoreline, and land regions.
CDSOIT has evident overall color shifts in multiple samples, while CycleGAN, CUT, and StegoGAN exhibit stripes, distorted textures, or displaced boundaries in some regions.
Pix2Pix and Parallel-GAN recover some scene structure, but the local colors and textures still differ from the reference images.
PCGL-GAN preserves parts of the water and land layout, although fine textures and boundaries are smoothed.
Large regions appear smooth in the outputs of E3Diff and cBBDM, but details are lost at some boundaries and within annotated regions. CRDRS also shows local color shifts and texture distortion in some samples.
Our method preserves the overall appearance and contours of the water bodies, shorelines, and artificial structures shown. The difference maps also illustrate the spatial distribution of residuals in these regions.

\begin{table}[t]
    \centering
    \small
    \caption{Quantitative comparison on the QXS--SAROPT dataset. The best results are marked in bold, and the second best results are underlined.
}
    \label{tab:qxs-saropt-comparison}
    \begin{tabular}{lccccc}
        \toprule
        Method & PSNR $\uparrow$ & LPIPS $\downarrow$ & DISTS $\downarrow$ & SAM $\downarrow$ & VIF $\uparrow$ \\
        \midrule
        CycleGAN~\citep{zhu2017unpaired} & 13.9893 & 0.7444 & 0.4629 & 7.2079 & 0.0167 \\
        Pix2Pix~\citep{isola2017image} & 15.5999 & 0.5770 & 0.3545 & 7.3680 & 0.0169 \\
        CUT~\citep{park2020contrastive} & 14.2007 & 0.6712 & 0.3952 & 7.8675 & 0.0184 \\
        Parallel-GAN~\citep{wang2022sar} & \underline{16.5241} & 0.6630 & 0.3879 & 6.9467 & 0.0175 \\
        StegoGAN~\citep{wu2024stegogan} & 14.9947 & 0.5968 & 0.3676 & 7.1069 & 0.0202 \\
        PCGL-GAN~\citep{chen2026towards} & 15.5136 & 0.5992 & 0.3653 & 7.7347 & 0.0241 \\
        CDSOIT~\citep{bai2023conditional} & 12.3415 & 0.7398 & 0.4754 & 10.8370 & 0.0052 \\
        E3Diff~\citep{qin2024efficient} & 15.2699 & 0.5347 & 0.3328 & 7.7284 & 0.0164 \\
        cBBDM~\citep{kim2025conditional} & 16.1654 & \underline{0.5241} & \underline{0.3307} & 7.4432 & \textbf{0.0255} \\
        CRDRS~\citep{zhang2026conditional} & 15.4927 & 0.5357 & 0.3320 & \underline{6.7919} & 0.0240 \\
        Ours & \textbf{16.8068} & \textbf{0.5064} & \textbf{0.3291} & \textbf{6.7180} & \underline{0.0249} \\
        \bottomrule
    \end{tabular}
\end{table}

\subsection{Ablation Studies}
\label{sec:ablation}

\begin{table}[t]
    \centering
    \footnotesize
    \caption{Component ablation study on the SAR2Opt dataset. The best results are marked in bold.}
    \label{tab:sar2opt-ablation}
    \setlength{\tabcolsep}{3.2pt}
    \renewcommand{\arraystretch}{1.12}
    \resizebox{\textwidth}{!}{%
    \begin{tabular}{@{}l@{\hspace{1.0em}}cccc@{\hspace{1.2em}}ccccc@{}}
        \toprule
        \multirow{2}{*}{Variant} & \multicolumn{4}{c}{Component} & \multicolumn{5}{c}{Metric} \\
        \cmidrule(lr){2-5}\cmidrule(lr){6-10}
        & \makecell{Swin Transformer\\block} & PGRB & CF-MoE & RPCL & PSNR $\uparrow$ & LPIPS $\downarrow$ & DISTS $\downarrow$ & SAM $\downarrow$ & VIF $\uparrow$ \\
        \midrule
        Baseline & $\times$ & $\times$ & $\times$ & $\times$ & 16.7162 & 0.5238 & 0.3105 & 5.7785 & 0.0123 \\
        + Swin Transformer block & $\checkmark$ & $\times$ & $\times$ & $\times$ & 17.3681 & 0.4530 & 0.2930 & 4.8572 & 0.0230 \\
        + PGRB & $\checkmark$ & $\checkmark$ & $\times$ & $\times$ & 18.0558 & 0.4392 & 0.2863 & 4.6472 & 0.0260 \\
        + CF-MoE & $\checkmark$ & $\times$ & $\checkmark$ & $\times$ & 18.1304 & 0.4049 & 0.2706 & 4.7846 & 0.0281 \\
        + PGRB + CF-MoE & $\checkmark$ & $\checkmark$ & $\checkmark$ & $\times$ & 18.3033 & 0.4000 & 0.2653 & 4.5723 & 0.0287 \\
        CFMoE-GAN & $\checkmark$ & $\checkmark$ & $\checkmark$ & $\checkmark$ & \textbf{18.3542} & \textbf{0.3755} & \textbf{0.2547} & \textbf{4.4986} & \textbf{0.0306} \\
        \bottomrule
    \end{tabular}%
    }
\end{table}

To verify the effectiveness of the proposed components, we conduct component ablation experiments for CFMoE-GAN on the SAR2Opt dataset. The results are shown in Table~\ref{tab:sar2opt-ablation}. The baseline is a conditional adversarial neural network, with PSNR of $16.7162$ and LPIPS of $0.5238$. After adding Swin Transformer blocks, PSNR increases to $17.3681$, and SAM decreases from $5.7785$ to $4.8572$, indicating that global context modeling can first alleviate part of the structural mismatch. PGRB and CF-MoE provide gains at different positions. After adding PGRB, PSNR increases to $18.0558$ and SAM decreases to $4.6472$. After adding CF-MoE, PSNR reaches $18.1304$, while LPIPS and DISTS decrease to $0.4049$ and $0.2706$, respectively. When PGRB is removed, the original encoder features from the skip connections are fused directly with the upsampled decoder features. Both the macro and micro routers compute their gating weights from the low- and high-frequency components of the current CF-MoE input. This indicates that PGRB sends SAR structural priors into skip connections and routing computation, mainly affecting geometric boundaries and spectral direction. CF-MoE separately combines the weighted path outputs within the low- and high-frequency groups, and is therefore more sensitive to perceptual texture and structural similarity. When PGRB and CF-MoE are used together, PSNR further increases to $18.3033$, and SAM decreases to $4.5723$, showing that structural priors and cross-frequency experts are not simple substitutes.

The benefits of RPCL are most evident in perceptual quality metrics. After incorporating RPCL, PSNR increases from $18.3033$ to $18.3542$, LPIPS decreases from $0.4000$ to $0.3755$, DISTS drops from $0.2653$ to $0.2547$, SAM declines from $4.5723$ to $4.4986$, and VIF rises from $0.0287$ to $0.0306$. Compared with the limited gain in PSNR, the improvements in LPIPS and DISTS are more pronounced, which is consistent with the design objective of RPCL to complement pixel error constraints and strengthen supervision over perceptual content and token relations. Relative to the baseline, CFMoE-GAN improves PSNR by $1.6380$ and increases VIF from $0.0123$ to $0.0306$, indicating that the four design components jointly support the final reconstruction quality and visual information fidelity.

\subsection{CF-MoE Structure Analysis}

\begingroup
\subsubsection{Routing Architecture Ablation}
\label{sec:cfmoe-routing-ablation}

We evaluate four configurations on SAR2Opt to examine the effects of the routing hierarchy, the shared expert, and the choice of macro fusion. Macro-only replaces within-group Top-$k$ routing with uniform averaging over sub-experts and retains macro routing. Micro-only keeps routing within each group and fixes both path weights to 0.5 in each of the low- and high-frequency groups. Each configuration disables the HEV balancing term associated with the routing level it removes. No shared expert removes the shared expert branch and retains both routing levels. Hard routing takes the argmax of each macro router at every spatial location, selecting one path per source frequency group at that location.

\begin{table}[htbp]
    \centering
    \small
    \caption{Routing architecture ablation on SAR2Opt. The best values are shown in bold.}
    \label{tab:cfmoe-routing-ablation}
    \begin{tabular}{lccccc}
        \toprule
        Configuration & PSNR $\uparrow$ & LPIPS $\downarrow$ & DISTS $\downarrow$ & SAM ($^{\circ}$) $\downarrow$ & VIF $\uparrow$ \\
        \midrule
        Macro-only & 18.2409 & 0.38519 & 0.25625 & 4.5446 & 0.02771 \\
        Micro-only & 18.2776 & 0.38165 & 0.25714 & 4.5980 & 0.02911 \\
        No shared expert & 18.2505 & 0.38588 & 0.25573 & 4.5940 & 0.02908 \\
        Hard routing & 18.2506 & 0.38146 & 0.25499 & 4.5483 & 0.02812 \\
        CFMoE-GAN & \textbf{18.3542} & \textbf{0.37546} & \textbf{0.25466} & \textbf{4.4986} & \textbf{0.03059} \\
        \bottomrule
    \end{tabular}
\end{table}

Table~\ref*{tab:cfmoe-routing-ablation} shows that CFMoE-GAN achieves the best results on all five metrics in this ablation. Compared with Macro-only and Micro-only, PSNR increases by 0.1132 and 0.0766, and LPIPS decreases by 0.00973 and 0.00619, respectively. The two configurations with a single routing level differ in their strengths. Micro-only achieves better PSNR, LPIPS, and VIF, while Macro-only yields lower DISTS and SAM. CFMoE-GAN achieves both lower perceptual distance and lower spectral angle error.

The shared expert and the choice of macro fusion also affect the metrics in this comparison. Relative to No shared expert, the full model raises PSNR by 0.1037 and reduces LPIPS by 0.01041. Compared with Hard routing, soft fusion increases PSNR by 0.1036, reduces SAM by 0.0497, and raises VIF from 0.02812 to 0.03059. The two configurations yield similar DISTS values.
\endgroup

\subsubsection{Analysis of cross-frequency expert contribution distribution}

To compare the relative responses of the four cross-frequency paths in CF-MoE during feature generation, we compute the effective contributions of L2L, L2H, H2L, and H2H on the test set. Since the probabilities produced by the two routers of Macro Cross-Frequency MoE are not in the same normalization space, we do not directly compare raw routing probabilities. Instead, we measure the response strength of each path in the final expert output. We multiply the macro routing weight by the path output aggregated by Micro Intra Group MoE, and average over the channel and spatial dimensions. For the $i$th sample and the $l$th CF-MoE module, the contribution strength of path $p\in\mathcal{P}$ is defined as
$
c_{i,p}^{(l)}
=
\operatorname{Mean}_{C,H,W}
\left|
\rho_{i,p}^{(l)}
\odot
\mathcal{E}_{i,p}^{(l)}
\right|
$.
Then, we average the contribution strengths over all CF-MoE modules and normalize the four paths within the same sample to obtain the relative contribution $a_{i,p}$.

\begin{figure}[t]
    \centering
    \includegraphics[width=0.95\linewidth]{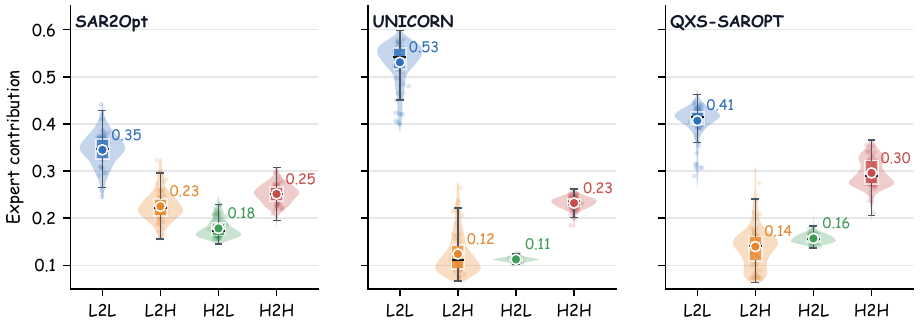}
    \caption{
    Cross-frequency expert contribution distributions on the SAR2Opt, UNICORN, and QXS--SAROPT datasets. Each violin plot denotes the normalized effective contribution distribution of one type of cross-frequency conversion expert over all test samples. The inner box shows the interquartile range, and the dot denotes the mean.
    }
    \label{fig:expert-contribution-violin}
\end{figure}

Fig.~\ref{fig:expert-contribution-violin} shows the distributions of relative path contributions across the three test sets. The mean relative contribution of each path is nonzero on every test set. On SAR2Opt, the values for L2L, L2H, H2L, and H2H are approximately 0.35, 0.23, 0.18, and 0.25, respectively, indicating a fairly balanced distribution. On UNICORN, L2L has the highest mean at about 0.53, with the remaining paths averaging approximately 0.12, 0.11, and 0.23, respectively. On QXS--SAROPT, L2L and H2H contribute about 0.41 and 0.30 on average, both exceeding the contributions of the other two paths. These results indicate that all four paths participate in feature fusion for the test samples and that their relative response magnitudes after gating follow different distributions across the three datasets.

\begingroup
\raggedbottom
\subsubsection{Spatial distribution analysis of multiscale routing weights}
\label{sec:multiscale-spatial-routing}

We use visualizations to analyze the spatial characteristics of path allocation in CF-MoE at different decoding scales. Specifically, we run inference with the trained model on SAR2Opt test samples, extract the macro gating weights at three scales, average the weights of corresponding paths across the two CF-MoE modules at each scale, and then resize them to the input image dimensions using bilinear interpolation. Since the gating weights are normalized independently within the low and high frequency groups, we examine their respective spatial routing preferences below. To explain the relationship between spatial routing and local cross-frequency requirements, we also present a frequency transition map constructed from paired SAR and ground-truth optical images. This map follows the image domain analysis used in the motivation figure and reflects relative texture strength in that domain; it is used only for qualitative comparison after inference, and ground-truth optical images do not participate in routing computation. Since the reference map is derived from the original images, whereas gating operates on internal features transformed through multiple layers, we focus on local correspondences at the regional level.

The farmland and forest example illustrates how spatial allocation within the low frequency group varies across different surface appearances. As shown in Fig.~\ref{fig:multiscale-routing-farmland-forest}, the frequency transition map mainly shows L2L in smoother farmland areas and L2H in forest regions with richer textures. At the $1/8$ scale, L2L has higher weights in some farmland areas on the left side of the image, while L2H forms a continuous area of higher weights near the forest between the center and the lower right. This regional contrast is locally consistent with the conversion requirements of preserving a smooth appearance and generating textures, indicating that the same low frequency input can adjust the fusion ratio between the two paths according to spatial content. The two paths are complementary in the figure because of normalization within the group; the interpretable aspect is the spatial partitioning of high and low weight regions as surface appearance varies.

The river and farmland example further reveals distinct spatial routing patterns within the high frequency group. As shown in Fig.~\ref{fig:multiscale-routing-river-farmland}, the scene contains water surfaces, river bars, and shorelines and roads along the river, with H2L and H2H regions interspersed in the frequency transition map. At the $1/16$ scale, H2L forms patches of higher weights over the river bars in the image center and neighboring areas, which locally correspond to some H2L regions in the frequency transition map; higher H2H weights are found more often along banded structures above and below these patches. This contrast between routing preferences for patches and bands is consistent with the design motivation of the high frequency group to recover smooth appearance and preserve structural boundaries, respectively, indicating that path allocation from the high frequency input is spatially selective. Overall, the cross-frequency routing of CF-MoE exhibits spatial selectivity and differences across scales, providing qualitative support for its ability to adjust multiscale path fusion according to local content.

\begin{figure}[t]
    \centering
    \setstretch{1}
    \setlength{\subfigtopskip}{0pt}
    \setlength{\subfigbottomskip}{0pt}
    \setlength{\subfigcapskip}{2pt}
    \setlength{\abovecaptionskip}{5pt}
    \setlength{\belowcaptionskip}{0pt}
    \subfigure[Farmland and forest scene\label{fig:multiscale-routing-farmland-forest}]{%
        \includegraphics[width=0.48\linewidth]{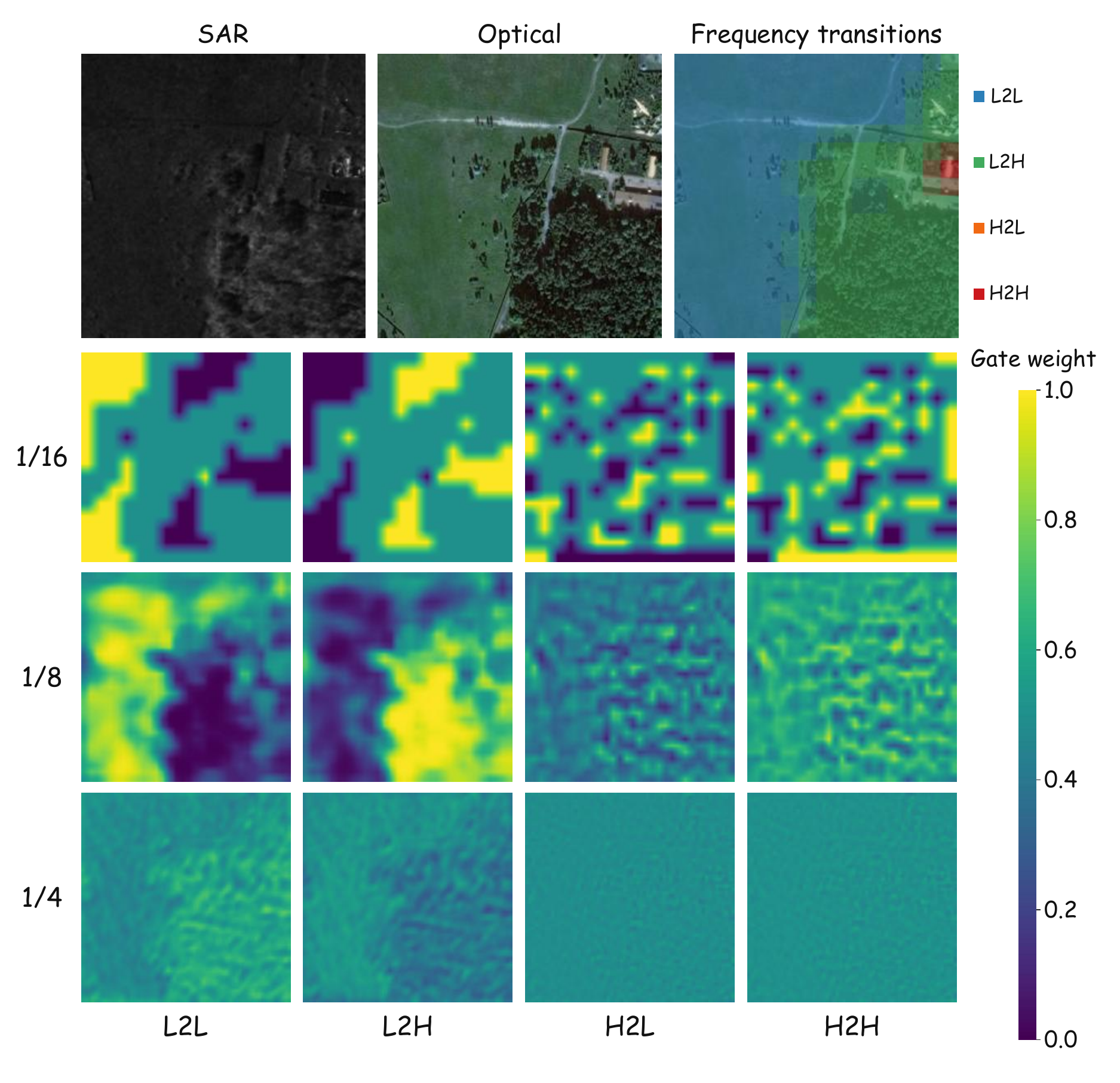}%
    }\hfill
    \subfigure[River and farmland scene\label{fig:multiscale-routing-river-farmland}]{%
        \includegraphics[width=0.48\linewidth]{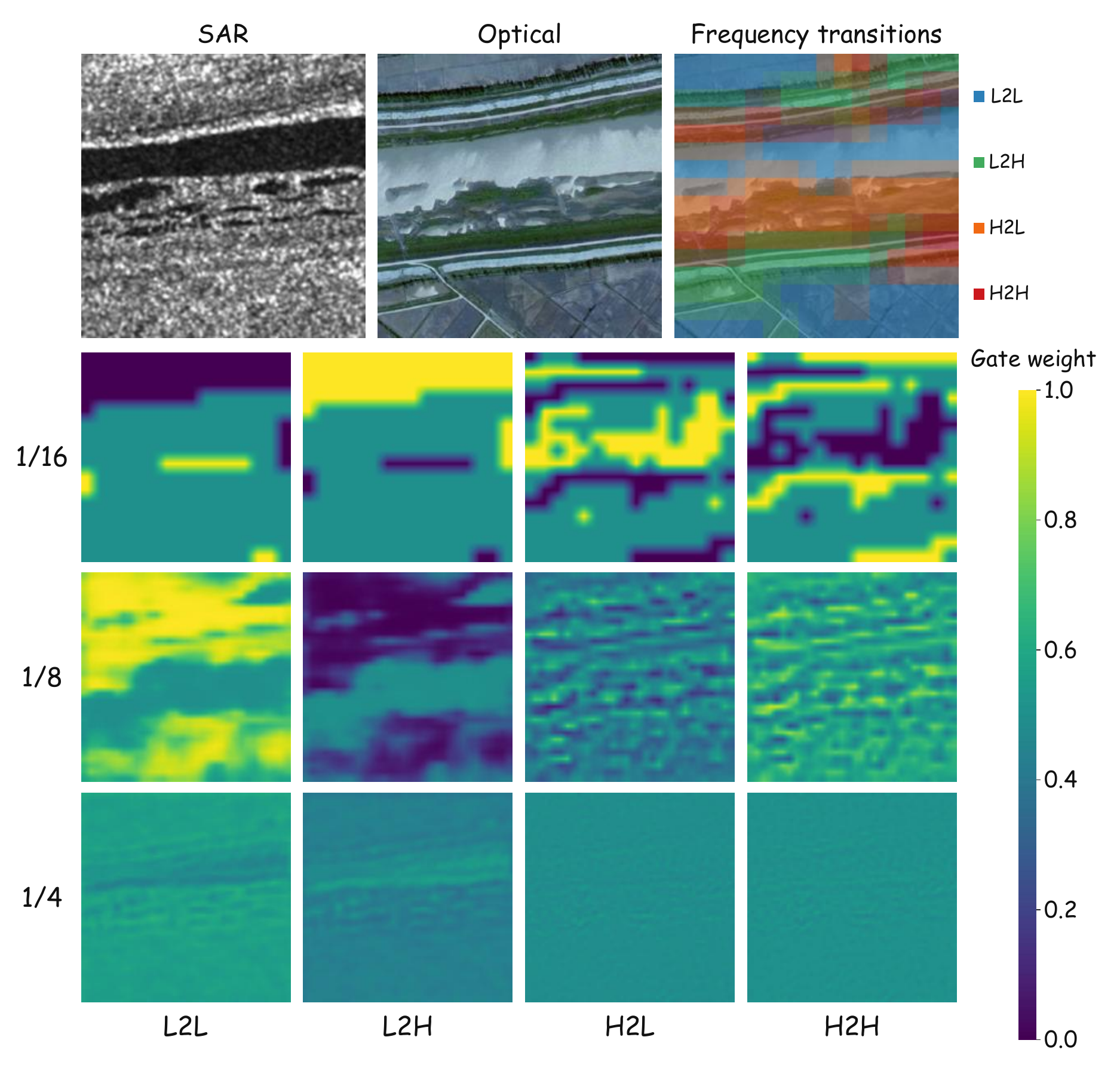}%
    }
    \caption{\protect\small Spatial distributions of multiscale routing weights in CF-MoE for two scene types. In each subfigure, the first row shows the SAR image, ground-truth optical image, and reference frequency transition map; the following three rows correspond to the $1/16$, $1/8$, and $1/4$ decoding scales, respectively, with columns showing the L2L, L2H, H2L, and H2H gating weights in that order.}
    \label{fig:multiscale-routing}
\end{figure}

\endgroup

\begin{figure}[t]
    \centering
    \includegraphics[width=\textwidth]{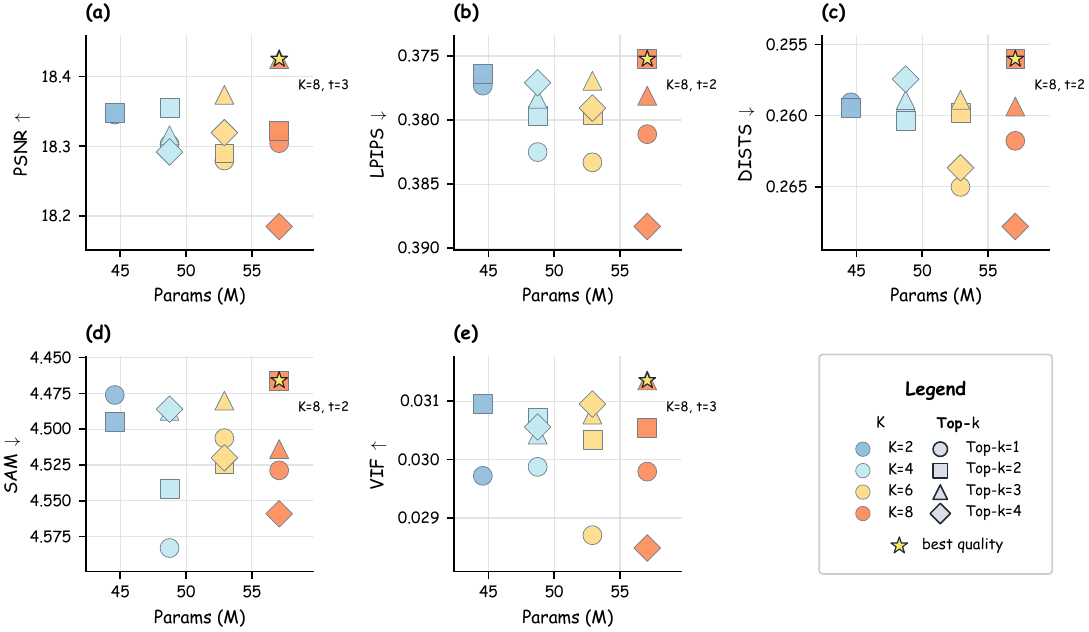}
    \caption{
    Parameter quality sensitivity analysis of the expert number and Top-$k$ activation number. The horizontal axis denotes model parameter count (Params, M), and the vertical axes denote PSNR, LPIPS, DISTS, SAM, and VIF. Different colors represent the number of sub-experts $K$, different markers represent the Top-$k$ activation number, and stars denote the best quality configuration for the corresponding metric.
    }
    \label{fig:param_quality_params_dense_topk}
\end{figure}

\subsubsection{Sensitivity analysis of expert number and \texorpdfstring{Top-$k$}{Top-k} routing}

To analyze the influence of the number of sub-experts $K$ and the activation number Top-$k$ in Micro Intra Group MoE on model performance and parameter scale, we further conduct parameter sensitivity experiments. Specifically, we set $K\in\{2,4,6,8\}$ and traverse different Top-$k$ configurations under the condition that Top-$k$ $\leq K$. Fig.~\ref{fig:param_quality_params_dense_topk} uses model parameter count (Params, M) as the horizontal axis and shows the changes of different metrics under different expert numbers and Top-$k$ configurations.

As shown in Fig.~\ref{fig:param_quality_params_dense_topk}, a larger expert pool usually corresponds to a higher model parameter count and can raise the performance ceiling, but performance does not increase monotonically with Top-$k$. Specifically, the best configurations for PSNR and VIF both appear at $K=8$ and Top-$k=3$, reaching $18.4254$ and $0.0314$, respectively. The best configurations for LPIPS, DISTS, and SAM all appear at $K=8$ and Top-$k=2$, reaching $0.3752$, $0.2560$, and $4.4660$, respectively. This shows that a larger expert pool can provide richer frequency mapping ability, helping characterize diverse structure and texture changes in S2OIT.

Further comparing different Top-$k$ results under the same $K$ shows that activating too many experts does not necessarily bring better generation quality. When $K=8$, Top-$k=4$ is clearly worse than Top-$k=2$ or $3$ on all five metrics, indicating that excessive experts in aggregation may weaken the discriminability of routing selection and introduce redundant or even conflicting frequency responses. Overall, $K=8$ with Top-$k=2$ or $3$ achieves a better balance between model parameter count and generation quality.

\begin{table}[t]
    \centering
    \small
    \caption{Comparative and ablation studies of heterogeneous expert structures on the SAR2Opt dataset. Results are reported as the mean $\pm$ standard deviation across 3 independent training seeds, with the best mean values in bold.}
    \label{tab:heterogeneous-expert-ablation}
    \resizebox{\columnwidth}{!}{%
    \begin{tabular}{lccccc}
        \toprule
        Expert structure
        & PSNR $\uparrow$
        & LPIPS $\downarrow$
        & DISTS $\downarrow$
        & SAM $\downarrow$
        & VIF $\uparrow$ \\
        \midrule
        Vanilla MoE
        & $17.9878 \pm 0.0415$
        & $0.4280 \pm 0.0029$
        & $0.3153 \pm 0.0020$
        & $4.9158 \pm 0.0225$
        & $0.0264 \pm 0.0002$ \\
        L2L-only
        & $18.2108 \pm 0.0373$
        & $0.3844 \pm 0.0024$
        & $0.2608 \pm 0.0012$
        & $4.6250 \pm 0.0210$
        & $0.0290 \pm 0.0001$ \\
        L2H-only
        & $18.2117 \pm 0.0410$
        & $0.3893 \pm 0.0024$
        & $0.2615 \pm 0.0016$
        & $4.5961 \pm 0.0201$
        & $0.0291 \pm 0.0002$ \\
        H2L-only
        & $18.2631 \pm 0.0343$
        & $0.3851 \pm 0.0018$
        & $0.2635 \pm 0.0015$
        & $4.7464 \pm 0.0197$
        & $0.0295 \pm 0.0002$ \\
        H2H-only
        & $18.1481 \pm 0.0399$
        & $0.3952 \pm 0.0027$
        & $0.2671 \pm 0.0016$
        & $4.9516 \pm 0.0224$
        & $0.0279 \pm 0.0002$ \\
        L2L$\leftrightarrow$H2H swap
        & $18.1433 \pm 0.0387$
        & $0.4096 \pm 0.0023$
        & $0.2679 \pm 0.0017$
        & $4.6762 \pm 0.0210$
        & $0.0279 \pm 0.0002$ \\
        L2H$\leftrightarrow$H2L swap
        & $18.2684 \pm 0.0430$
        & $0.3916 \pm 0.0022$
        & $0.2640 \pm 0.0015$
        & $4.5685 \pm 0.0215$
        & $0.0299 \pm 0.0002$ \\
        \midrule
        Heterogeneous
        & $\mathbf{18.3247 \pm 0.0485}$
        & $\mathbf{0.3775 \pm 0.0021}$
        & $\mathbf{0.2570 \pm 0.0020}$
        & $\mathbf{4.5065 \pm 0.0204}$
        & $\mathbf{0.0305 \pm 0.0001}$ \\
        \bottomrule
    \end{tabular}%
    }
\end{table}

\subsubsection{Analysis of heterogeneous expert structures}
To verify the effectiveness of the heterogeneous expert design in CF-MoE, we conduct controlled experiments from two perspectives: the diversity of expert architectures and their alignment with cross-frequency paths; the results are presented in Table~\ref{tab:heterogeneous-expert-ablation}. For each configuration, we perform training on SAR2Opt with 3 independent seeds, compute all metrics for each run on the same test set, and then summarize the three runs as the mean $\pm$ standard deviation.
Vanilla MoE comprises experts with identical architectures and independent parameters and has a parameter count comparable to CF-MoE, providing a conventional MoE reference at a similar capacity for the heterogeneous expert design. L2L-only, L2H-only, H2L-only, and H2H-only replace all groups with a single type of expert structure to test the role of structural diversity. The L2L$\leftrightarrow$H2H swap and L2H$\leftrightarrow$H2L swap settings exchange the expert architectures of the corresponding paths, respectively; both retain all four heterogeneous structures and are retrained to test whether the assignment of these structures to paths affects generation quality.

Table~\ref{tab:heterogeneous-expert-ablation} shows that the Heterogeneous configuration, which corresponds to CF-MoE, outperforms Vanilla MoE and the four homogeneous settings in the mean values of PSNR, LPIPS, DISTS, SAM, and VIF. Compared with Vanilla MoE, the Heterogeneous configuration reduces mean LPIPS and DISTS by $0.0505$ and $0.0583$, respectively, and increases mean PSNR by $0.3369$. It also yields a lower mean SAM and a higher mean VIF. Among the four homogeneous settings, the best mean values are obtained by H2L-only for PSNR and VIF, L2L-only for LPIPS and DISTS, and L2H-only for SAM; no single structure dominates all metrics. Relative to the best homogeneous setting for each metric, the heterogeneous configuration increases the mean PSNR by $0.0616$, decreases the mean LPIPS, DISTS, and SAM by $0.0069$, $0.0038$, and $0.0896$, respectively, and improves the mean VIF by $0.0010$. These results support assigning distinct expert architectures to different cross-frequency paths to balance reconstruction accuracy, perceptual quality, and spectral consistency.

The architecture swap results further support the role of matching expert structures to cross-frequency paths.
Compared with L2L$\leftrightarrow$H2H swap, CF-MoE increases the mean PSNR by $0.1814$ and reduces the mean LPIPS and DISTS by $0.0321$ and $0.0109$, respectively; relative to L2H$\leftrightarrow$H2L swap, the mean PSNR rises by $0.0563$ , while the mean LPIPS and DISTS decrease by $0.0141$ and $0.0070$, respectively, and the mean SAM and VIF are also better than those of both swap settings. Both swap settings preserve the four heterogeneous structures, yet after repeated independent training runs, their mean results on all five metrics remain inferior to those of the original configuration, indicating that structural diversity alone is insufficient to achieve the same generation quality. This finding indicates that expert structures should be assigned according to the transformation objective of each cross-frequency path.

\begingroup
\subsubsection{Effectiveness analysis of the dynamic frequency decoupling module}
\label{sec:dfad-ablation}

To examine the effectiveness of dynamic frequency decoupling, we replace DFAD with Gaussian filtering and wavelet decomposition in separate experiments on SAR2Opt, keeping the remaining network architecture, data splits, and training and evaluation settings unchanged.

\begin{table}[t]
    \centering
    \small
    \setlength{\tabcolsep}{5pt}
    \caption{Comparison of different frequency decomposition methods on SAR2Opt. The best values are marked in bold.}
    \label{tab:dfad-ablation}
    \begin{tabular}{lccccc}
        \toprule
        Decomposition method & PSNR $\uparrow$ & LPIPS $\downarrow$ & DISTS $\downarrow$ & SAM $\downarrow$ & VIF $\uparrow$ \\
        \midrule
        Gaussian decomposition & 18.1985 & 0.3891 & 0.2647 & 4.5340 & 0.0292 \\
        Wavelet decomposition & 18.2560 & 0.3875 & 0.2602 & 4.5006 & 0.0291 \\
        DFAD & \textbf{18.3542} & \textbf{0.3755} & \textbf{0.2547} & \textbf{4.4986} & \textbf{0.0306} \\
        \bottomrule
    \end{tabular}
\end{table}

Table~\ref{tab:dfad-ablation} shows that DFAD achieves the best results on all five metrics. Compared with Gaussian filtering and wavelet decomposition, DFAD improves PSNR by $0.1557$ and $0.0982$, respectively, with corresponding LPIPS reductions of $3.49\%$ and $3.10\%$. DFAD predicts filter kernels for individual channel groups from the input context, allowing the extraction of the smooth base and residual to adapt to sample content and providing more flexible representations for subsequent cross-frequency transformations.
\endgroup

\begingroup
\subsection{Effectiveness Analysis of the HEV Loss}
\label{sec:hev-analysis}

To examine the effects of HEV on generation quality and routing allocation during training, we keep the full CFMoE-GAN architecture and the GAN, $L_1$, and RPCL losses fixed on SAR2Opt, and compare Baseline, which has no additional routing loss, with configurations that add Switch Auxiliary Loss~\citep{fedus2022switch}, Router z-Loss~\citep{zoph2022st}, or HEV. All four settings are trained for 300 epochs and evaluated using the weights from the final epoch. To observe changes in allocation throughout training, Fig.~\ref{fig:hev-macro-routing} and Fig.~\ref{fig:hev-micro-routing} show the macro path weights and micro sub-expert gating weights of CFMoE, respectively; all values are averaged over training samples and spatial locations within each epoch. For ease of visualization, this experiment sets $K=4$.

\begin{table}[t]
    \centering
    \small
    \setlength{\tabcolsep}{4pt}
    \caption{Comparison of different routing losses on SAR2Opt. The best values are marked in bold.}
    \label{tab:hev-routing-loss}
    \begin{tabular}{>{\raggedright\arraybackslash}p{0.38\textwidth}ccccc}
        \toprule
        Routing loss & PSNR  $\uparrow$ & LPIPS $\downarrow$ & DISTS $\downarrow$ & SAM $\downarrow$ & VIF $\uparrow$ \\
        \midrule
        Baseline & 18.2383 & 0.3852 & 0.2695 & 4.5562 & 0.02899 \\
        Switch Auxiliary Loss~\citep{fedus2022switch} & 18.3042 & 0.3784 & 0.2666 & 4.5696 & 0.02969 \\
        Router z-Loss~\citep{zoph2022st} & 18.3088 & 0.3788 & 0.2676 & 4.5640 & 0.02967 \\
        HEV (Ours) & \textbf{18.3211} & \textbf{0.3764} & \textbf{0.2579} & \textbf{4.5467} & \textbf{0.03042} \\
        \bottomrule
    \end{tabular}
\end{table}

HEV achieves the best results on all five metrics in this comparison, as shown in Table~\ref{tab:hev-routing-loss}. Relative to Baseline, PSNR increases by $0.0828$ and DISTS decreases by $0.0116$; compared with Switch Auxiliary Loss and Router z-Loss, DISTS decreases by $0.0087$ and $0.0097$, respectively, with corresponding PSNR gains of $0.0169$ and $0.0123$.

The curves for routing between groups show that HEV alleviates a persistent preference for a single path at the low frequency input of the illustrated module, as shown in Fig.~\ref{fig:hev-macro-routing}. In Baseline, the L2L and L2H weights repeatedly alternate over a wide range, whereas the Switch auxiliary loss and z-loss configurations favor L2L over extended periods; under HEV, the two paths maintain closer average weights, without the same persistent allocations near zero or one. H2L and H2H retain some weight in all four settings, with relatively small differences. The gating curves within groups in Fig.~\ref{fig:hev-micro-routing} further reveal how allocation varies among sub-experts. The low frequency paths in Baseline exhibit weight concentration and changes in the dominant expert, while the z-loss configuration gradually allocates the vast majority of the weight in each of the two low frequency paths to a single expert. With the Switch auxiliary loss, some experts remain at low weights for prolonged periods. Under HEV, the weights are more dispersed overall, particularly in H2L and H2H, although L2H still contains experts with low weights during certain stages. These results support the role of HEV in alleviating weight concentration at both levels within the illustrated module and improving generation quality in these comparisons.

\begin{figure}[t]
    \centering
    \includegraphics[width=\textwidth]{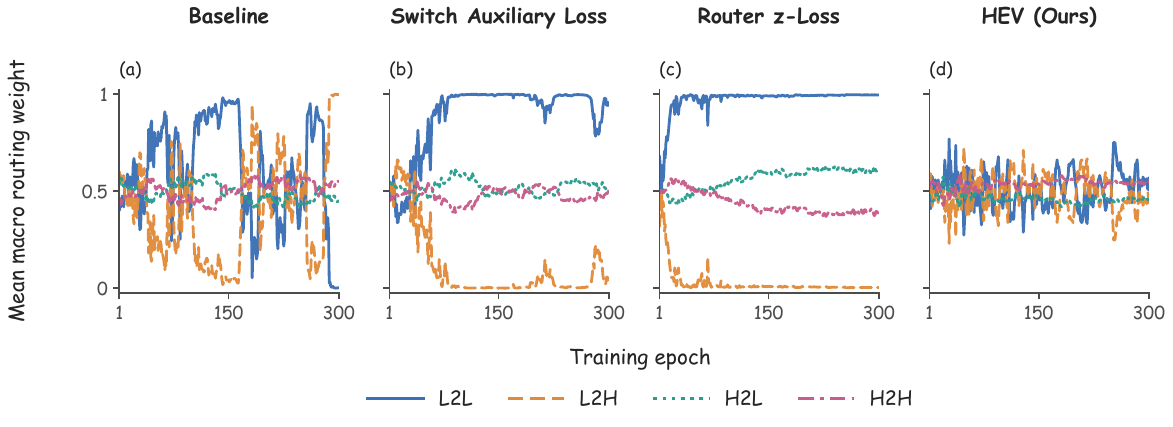}
    \caption{Changes in the path weights between groups in CF-MoE over 300 epochs. Each curve shows the mean of $\rho$ over training samples and spatial locations within each epoch.}
    \label{fig:hev-macro-routing}
\end{figure}

To further examine routing consistency under similar inputs, we use the HEV model from epoch 300, apply mild multiplicative Gaussian perturbations to 100 images from the SAR2Opt test set, and compute the mean absolute difference between the gating weights for the original and perturbed inputs at corresponding spatial locations in the CFMoE module. The differences for routing between groups and within groups are 0.0256 and 0.0295, respectively, both below the reference values of 0.4685 and 0.3535 for random image pairs. This indicates that the routing weights of this module remain relatively consistent under the mild input perturbations tested.

\begin{figure}[t]
    \centering
    \includegraphics[width=\textwidth]{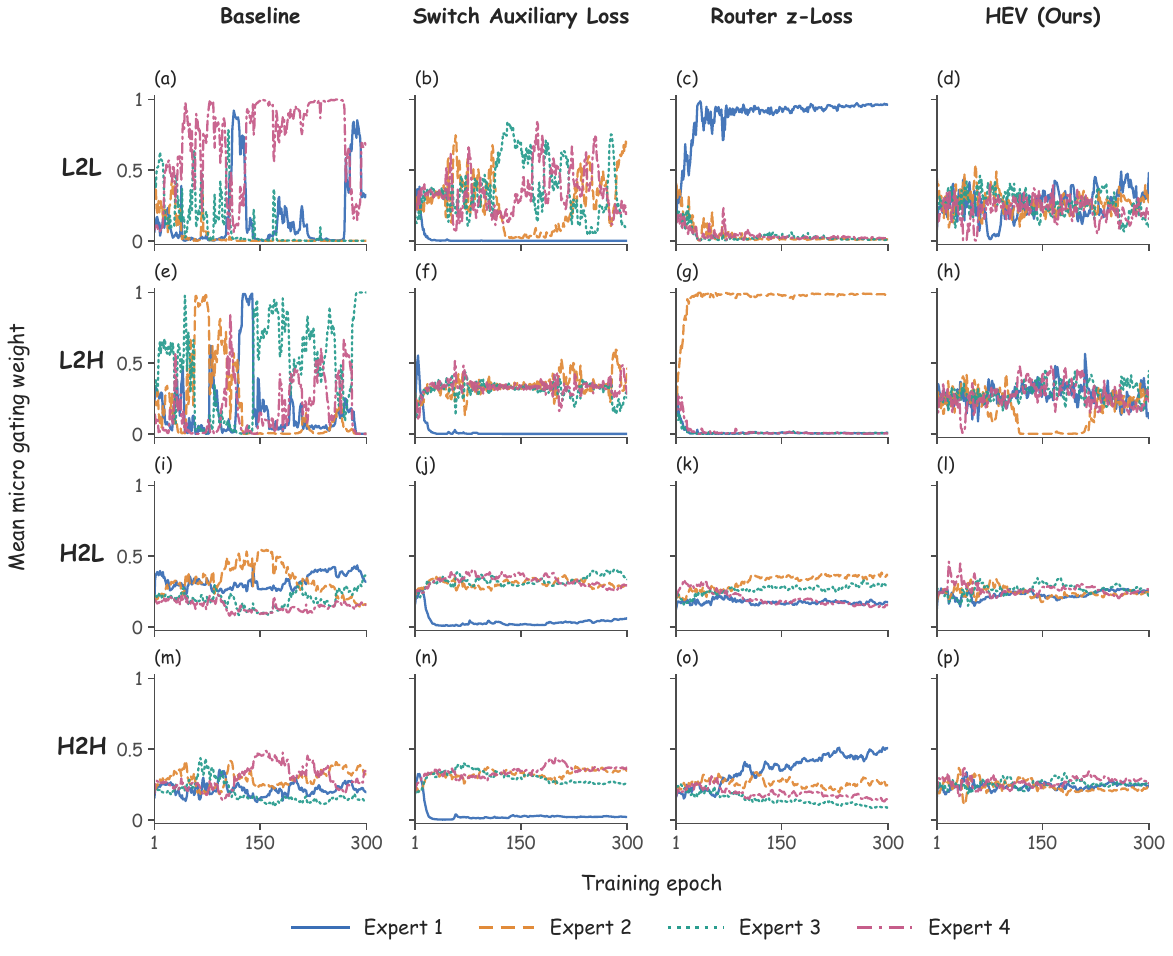}
    \caption{Changes in the gating weights of sub-experts within CF-MoE groups over 300 epochs. Rows correspond to the four cross-frequency paths, and columns to the four loss configurations. Each curve shows the mean of $\eta_{p,j}$ over training samples and spatial locations within each epoch.}
    \label{fig:hev-micro-routing}
\end{figure}
\endgroup

\begingroup
\subsection{Analysis of the effectiveness and components of RPCL}
\label{sec:rpcl-analysis}

To analyze the role of RPCL, we conduct three sets of comparisons on SAR2Opt: introducing RPCL supervision into Pix2Pix; replacing the DINO feature extractor in RPCL with VGG; and removing RPCL or retaining MLPL or TARL alone. All configurations use the same test set and evaluation protocol, with the results presented in Table~\ref{tab:rpcl-analysis}.

The comparison between generative models indicates that the performance gains of CFMoE-GAN cannot be attributed solely to supervision from pretrained models. With the same DINO representations and RPCL supervision, CFMoE-GAN improves PSNR by $1.1960$ and reduces LPIPS by $0.0730$ compared with Pix2Pix, while also improving the other three metrics; after RPCL is removed, CFMoE-GAN still outperforms Pix2Pix + RPCL on all five measures. The feature extractor comparison further shows that, with the loss components and all other settings held constant, DINO increases PSNR by $0.0689$ and lowers LPIPS and DISTS by $0.0203$ and $0.0082$, respectively, relative to VGG, while improving SAM and VIF.

Ablation of the loss components shows that MLPL and TARL affect the evaluation metrics differently. Compared with the configuration without RPCL, using MLPL alone reduces LPIPS and DISTS to $0.3735$ and $0.2520$, respectively, the lowest values in the table, but decreases PSNR and increases SAM; using TARL alone lowers SAM from $4.5723$ to $4.5135$ and also improves PSNR, DISTS, and VIF, while LPIPS rises to $0.4047$. With both losses combined, all five metrics improve over the configuration without RPCL; PSNR, SAM, and VIF are better than those obtained with either loss alone, whereas LPIPS and DISTS are $0.0020$ and $0.0027$ higher, respectively, than with MLPL alone. These findings reflect the tradeoffs among multiple metrics when local perceptual and relational constraints are optimized jointly.

\begin{table}[H]
    \centering
    \small
    \caption{Comparative and ablation studies of RPCL on SAR2Opt.}
    \label{tab:rpcl-analysis}
    \begin{tabular}{lccccc}
        \toprule
        Variant & PSNR  $\uparrow$ & LPIPS $\downarrow$ & DISTS $\downarrow$ & SAM $\downarrow$ & VIF $\uparrow$ \\
        \midrule
        w/o RPCL & 18.3033 & 0.4000 & 0.2653 & 4.5723 & 0.0287 \\
        Pix2Pix + RPCL & 17.1582 & 0.4485 & 0.2971 & 5.3820 & 0.0175 \\
        RPCL (VGG) & 18.2853 & 0.3958 & 0.2629 & 4.5156 & 0.0297 \\
        MLPL only & 18.2817 & \textbf{0.3735} & \textbf{0.2520} & 4.6184 & 0.0300 \\
        TARL only & 18.3130 & 0.4047 & 0.2639 & 4.5135 & 0.0297 \\
        CFMoE-GAN & \textbf{18.3542} & 0.3755 & 0.2547 & \textbf{4.4986} & \textbf{0.0306} \\
        \bottomrule
    \end{tabular}
\end{table}

\endgroup

\subsection{Sensitivity Analysis of Loss Weights}

\begin{figure}[t]
    \centering
    \includegraphics[width=\textwidth]{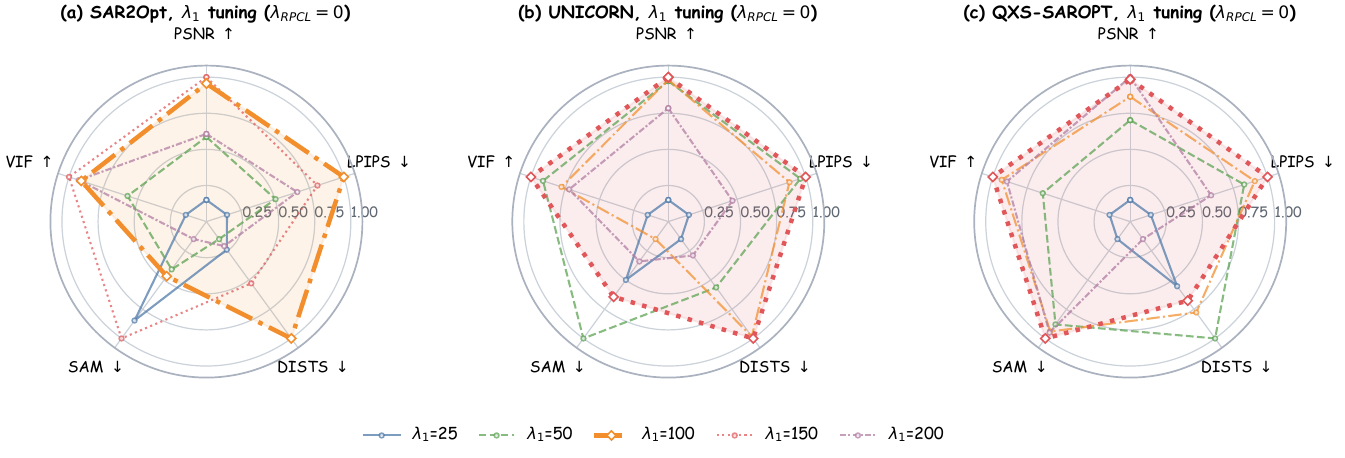}
    \caption{Sensitivity analysis of the reconstruction loss weight $\lambda_{1}$ on SAR2Opt, UNICORN, and QXS--SAROPT, where $\lambda_{\mathrm{RPCL}}=0$. Thicker diamond marker curves indicate the final selected settings.}
    \label{fig:loss_radar_l1}
\end{figure}

\begin{figure}[t]
    \centering
    \includegraphics[width=\textwidth]{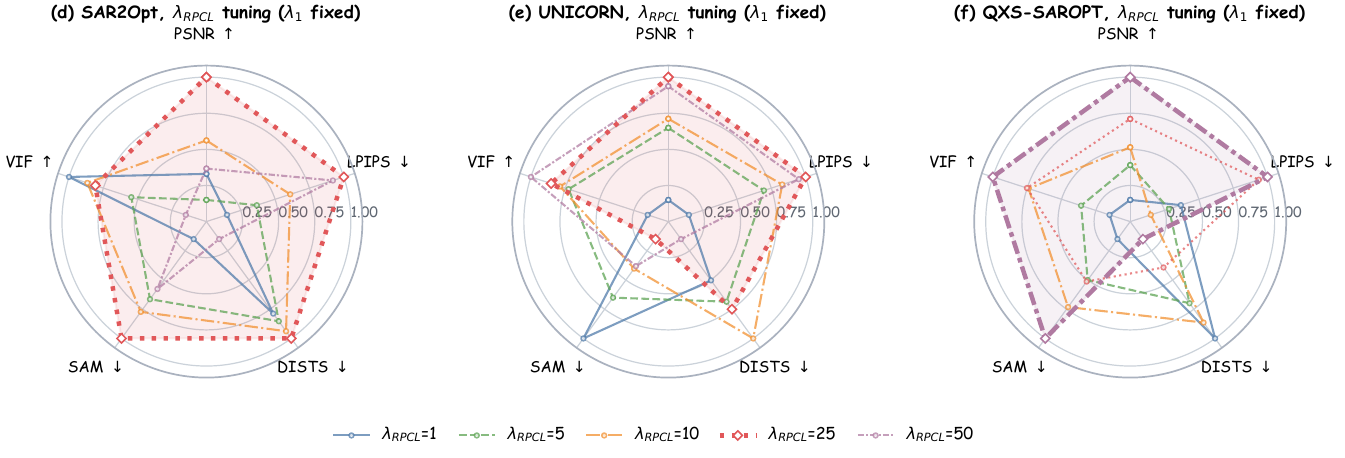}
    \caption{Sensitivity analysis of the RPCL weight $\lambda_{\mathrm{RPCL}}$ on SAR2Opt, UNICORN, and QXS--SAROPT. Thicker diamond marker curves indicate the final selected settings.}
    \label{fig:loss_radar_rpcl}
\end{figure}

To further analyze the influence of key loss weights in the training objective on model performance, we conduct loss weight sensitivity experiments on the SAR2Opt, UNICORN, and QXS--SAROPT datasets. All loss weight tuning is performed on a validation set that is entirely independent of the test set. The experiments use a two-stage tuning strategy. First, we fix $\lambda_{\mathrm{RPCL}}=0$ and search the weight of the pixel reconstruction loss in $\lambda_{1}\in\{25,50,100,150,200\}$. Then, we fix the $\lambda_{1}$ selected in the first stage and search the weight of the relational perceptual alignment loss in $\lambda_{\mathrm{RPCL}}\in\{1,5,10,25,50\}$. The weight of the hierarchical expert balancing loss $\lambda_{\mathrm{HEV}}$ is set to 0.1 by default in this group of experiments, so the analysis focuses on the tradeoff between pixel-level reconstruction constraints and relational perceptual supervision. Because the five evaluation metrics have different scales and directions, Fig.~\ref{fig:loss_radar_l1} and Fig.~\ref{fig:loss_radar_rpcl} apply min--max normalization separately to each dataset, each tuning stage, and each metric.

Fig.~\ref{fig:loss_radar_l1} shows that $\lambda_{1}$ has clear effects on the optimal balance point across different datasets. SAR2Opt obtains a more balanced overall performance at $\lambda_{1}=100$, indicating that a medium strength pixel constraint can form a stable tradeoff among reconstruction accuracy, perceptual quality, and visual information preservation. When $\lambda_{1}$ continues to increase, some metrics still improve, but the overall radar chart shape begins to shift toward individual metrics. UNICORN has a better overall area and multi metric balance at $\lambda_{1}=150$, indicating that small-scale targets and dense structures in this dataset require stronger pixel consistency constraints to stabilize training. QXS--SAROPT prefers $\lambda_{1}=150$, which is consistent with its large homogeneous regions and clear artificial boundaries. A stronger reconstruction loss helps suppress overall color bias and maintain low-frequency consistency in regions such as water bodies, bare land, and harbor facilities.

After fixing $\lambda_{1}$, Fig.~\ref{fig:loss_radar_rpcl} further shows the influence of the RPCL weight on the strength of relational perceptual supervision. SAR2Opt and UNICORN at $\lambda_{\mathrm{RPCL}}=25$ and QXS--SAROPT at $\lambda_{\mathrm{RPCL}}=50$ obtain relatively stable overall performance, indicating that a moderate RPCL weight can improve perceptual structure consistency without suppressing the constraints of the pixel reconstruction term on low-frequency colors and geometric contours. A smaller $\lambda_{\mathrm{RPCL}}$ cannot fully use the cross-modal structural supervision provided by DINO token features and self-similarity relations, while an excessively large $\lambda_{\mathrm{RPCL}}$ may make the optimization process overly biased toward perceptual relations, causing degradation in some evaluation metrics. Based on the two-stage sensitivity analysis, we choose $\lambda_{1}=100$, $150$, and $150$ for SAR2Opt, UNICORN, and QXS--SAROPT, respectively, and use $\lambda_{\mathrm{RPCL}}=25$, $25$, and $50$, respectively, to obtain a more stable multi metric tradeoff.

\subsection{Training Cost and Inference Efficiency Analysis}

Table~\ref{tab:gan-training-cost} compares the training cost and inference efficiency of the methods on SAR2Opt. The experiments were conducted on an NVIDIA RTX 4090 using FP32 precision, inputs of $256\times256$, and a batch size $B=1$. Training time is averaged over $3$ complete epochs; for E3Diff, it is the sum of one epoch from each of its two stages.

The combined parameter count of the generator and discriminator in CFMoE-GAN is $57.049$M, close to the $57.183$M of Pix2Pix and below those of the three diffusion methods. Its training time is $146$ s, longer than those of CycleGAN, CUT, and Pix2Pix but shorter than that of StegoGAN. During inference, CFMoE-GAN requires $43.772$ GFLOPs, less computation than CycleGAN, CUT, and StegoGAN but more than Pix2Pix; however, its latency of $15.759$ ms and peak memory usage of $290$ MiB exceed those of the four GAN baselines, while its memory consumption is lower than that of the three diffusion methods. 
With the FLOPs and latency of the diffusion methods in the table reported per sampling step, CFMoE-GAN achieves an inference latency of $15.759$ ms, lower than the per-step latencies of CDSOIT ($26.341$ ms) and E3Diff ($16.372$ ms) but higher than that of cBBDM ($9.526$ ms), while diffusion models generally require multiple sampling steps to generate a complete image.
Taken together, CFMoE-GAN has fewer parameters and a lower peak memory requirement than the diffusion configurations evaluated, and achieves faster complete image generation than those using multiple sampling steps. Its inference latency and memory overhead remain higher than those of the GAN baselines.

\begin{table}[!htbp]
    \centering
    \footnotesize
    \renewcommand{\arraystretch}{1.18}
    \caption{Comparison of computational cost and inference efficiency on the SAR2Opt dataset.}
    \label{tab:gan-training-cost}
    \setlength{\tabcolsep}{1.8pt}
    \begin{tabular*}{\linewidth}{@{\extracolsep{\fill}}lccccccc@{}}
        \toprule
        Method
        & \makecell[c]{Generator\\(M)}
        & \makecell[c]{Discriminator\\(M)}
        & \makecell[c]{Total\\params\\(M)}
        & \makecell[c]{Training\\time (s)}
        & \makecell[c]{FLOPs\\(GFLOPs)}
        & \makecell[c]{Inference\\latency\\(ms)}
        & \makecell[c]{Peak\\memory\\(MiB)} \\
        \midrule
        CycleGAN~\cite{zhu2017unpaired} & 22.756 & 5.529 & 28.286 & 139 & 99.298 & 4.425 & 79 \\
        Pix2Pix~\cite{isola2017image} & 54.414 & 2.769 & 57.183 & 26 & 12.108 & 3.285 & 224 \\
        CUT~\cite{park2020contrastive} & 11.378 & 2.765 & 14.143 & 110 & 128.507 & 5.401 & 127 \\
        StegoGAN~\cite{wu2024stegogan} & 25.707 & 5.529 & 31.236 & 187 & 99.298 & 4.431 & 87 \\
        CDSOIT~\cite{bai2023conditional} & \textemdash & \textemdash & 164.309 & 184 & 667.297 & 26.341 & 924 \\
        E3Diff~\cite{qin2024efficient} & \textemdash & \textemdash & 195.729 & 307 & 382.218 & 16.372 & 1034 \\
        cBBDM~\cite{kim2025conditional} & \textemdash & \textemdash & 292.417 & 100 & 253.123 & 9.526 & 1514 \\
        \midrule
        CFMoE-GAN & 48.743 & 8.306 & 57.049 & 146 & 43.772 & 15.759 & 290 \\
        \bottomrule
    \end{tabular*}
\end{table}

\begin{table}[!htbp]
    \centering
    \footnotesize
    \caption{Influence of different pretrained DINO encoders in RPCL. The best quality result for each dataset and metric is marked in bold.}
    \label{tab:dinov3-backbone-analysis}
    \setlength{\tabcolsep}{3pt}
    \begin{tabular}{@{}llcccccc@{}}
        \toprule
        Dataset & DINO encoder & PSNR $\uparrow$ & LPIPS $\downarrow$ & DISTS $\downarrow$ & SAM $\downarrow$ & VIF $\uparrow$ & \makecell{Time / epoch\\(s)} \\
        \midrule
        \multirow{4}{*}{SAR2Opt}
        & ViT-S/16 LVD & 17.9883 & 0.3944 & \textbf{0.2478} & 4.6314 & 0.0271 & 45 \\
        & ViT-B/16 LVD & 18.2729 & 0.3883 & 0.2479 & 4.5111 & 0.0303 & 47 \\
        & ViT-L/16 LVD & \textbf{18.4083} & 0.3792 & 0.2597 & 4.5092 & \textbf{0.0307} & 55 \\
        & ViT-L/16 SAT & 18.3542 & \textbf{0.3755} & 0.2547 & \textbf{4.4986} & 0.0306 & 55 \\
        \midrule
        \multirow{4}{*}{UNICORN\textsuperscript{\textdagger}}
        & ViT-S/16 LVD & 20.3410 & 0.4185 & 0.2753 & 0.8718 & 0.0310 & 59 \\
        & ViT-B/16 LVD & 21.2070 & 0.3657 & 0.2538 & 0.5592 & 0.0415 & 62 \\
        & ViT-L/16 LVD & \textbf{22.0390} & 0.3243 & 0.2544 & 0.6207 & \textbf{0.0588} & 78 \\
        & ViT-L/16 SAT & 21.9403 & \textbf{0.3236} & \textbf{0.2503} & \textbf{0.5344} & 0.0539 & 78 \\
        \midrule
        \multirow{4}{*}{QXS--SAROPT}
        & ViT-S/16 LVD & 16.4198 & 0.5083 & 0.3117 & 6.8972 & 0.0238 & 106 \\
        & ViT-B/16 LVD & 16.4704 & \textbf{0.4982} & \textbf{0.3045} & 6.7816 & 0.0248 & 111 \\
        & ViT-L/16 LVD & 16.6626 & 0.5030 & 0.3269 & 6.7591 & 0.0239 & 138 \\
        & ViT-L/16 SAT & \textbf{16.8068} & 0.5064 & 0.3291 & \textbf{6.7180} & \textbf{0.0249} & 138 \\
        \bottomrule
    \end{tabular}
    \par\smallskip
    \parbox{\textwidth}{\raggedright
        \textsuperscript{\textdagger} For UNICORN's monochrome reference images, SAM serves only as an auxiliary measure of achromatic consistency in the three-channel outputs.
    }
\end{table}

\subsection{Analysis of DINO Pretrained Encoder Selection}

Because the RPCL loss uses a frozen DINO encoder to extract multi-layer token features and self-similarity relations, the capacity and pretraining source of the pretrained encoder directly affect the quality of the supervision signal. To analyze this design choice, we conduct experiments on the DINO pretrained model used in RPCL. Table~\ref{tab:dinov3-backbone-analysis} compares ViT-S/16 LVD, ViT-B/16 LVD, ViT-L/16 LVD, and ViT-L/16 SAT in terms of performance on the three datasets and training time per epoch at a batch size of 4.

Table~\ref{tab:dinov3-backbone-analysis} shows that a larger DINO encoder usually provides more effective perceptual and relational supervision for RPCL. Taking LVD pretrained models as an example, after upgrading from ViT-S/16 to ViT-B/16 and ViT-L/16, PSNR increases progressively on all three datasets, while VIF generally improves and LPIPS exhibits a downward trend on SAR2Opt and UNICORN. This indicates that stronger token representations help reduce reconstruction error and preserve more visual information. Meanwhile, capacity increase is not monotonically superior on all metrics. For example, the best DISTS values on SAR2Opt and QXS--SAROPT appear with ViT-S/16 LVD and ViT-B/16 LVD, respectively, and ViT-L/16 LVD on UNICORN is also weaker than ViT-B/16 LVD in SAM. This shows that encoder selection in RPCL should not simply pursue model scale, but should also consider the match between pretrained representations and dataset scene distributions. Under the same ViT-L/16 architecture, the difference between LVD and SAT mainly comes from pretraining data and representation distribution. ViT-L/16 LVD is more biased toward pixel reconstruction and visual information fidelity. It obtains the highest PSNR and VIF on SAR2Opt and the highest PSNR and VIF on UNICORN; on QXS--SAROPT, ViT-B/16 LVD achieves the lowest LPIPS and DISTS. In contrast, ViT-L/16 SAT performs better on some metrics that depend more on remote sensing structures and consistency in channel vector direction. It obtains the lowest LPIPS and SAM on SAR2Opt, the lowest LPIPS, DISTS, and SAM on UNICORN, and the highest PSNR, lowest SAM, and highest VIF on QXS--SAROPT. This result shows that SAT representations are not absolutely superior to LVD on all metrics, but they improve perceptual distance, structural texture, or spectral direction related metrics on multiple datasets.

In terms of training cost, the cost brought by larger encoder capacity is expected. On SAR2Opt, UNICORN, and QXS--SAROPT, the time per epoch increases from $45$ s, $59$ s, and $106$ s to $55$ s, $78$ s, and $138$ s when moving from ViT-S/16 LVD to ViT-L/16 LVD, respectively. ViT-L/16 LVD and ViT-L/16 SAT have the same training time on the same datasets. Since the DINO encoder in RPCL is frozen, this additional time mainly comes from forward feature extraction and does not increase trainable parameters. Considering the performance distribution, adaptation of remote sensing pretrained representations, and training cost, we adopt ViT-L/16 SAT as the frozen DINO encoder in RPCL. If an application scenario places more emphasis on PSNR and VIF on SAR2Opt or UNICORN, ViT-L/16 LVD can also serve as an alternative configuration; if LPIPS and DISTS on QXS--SAROPT are prioritized, ViT-B/16 LVD can be considered.

\section{Conclusion} \label{Conclusion}
To address cross-frequency uncertainty in S2OIT, we propose the Cross-Frequency Mixture of Experts GAN, CFMoE-GAN. The core observation is that the frequency strength of a local SAR response cannot directly determine whether the target optical region should remain smooth, generate texture, suppress pseudo high-frequency, or retain boundaries. Based on this observation, CFMoE-GAN incorporates the Cross-Frequency Mixture of Experts (CF-MoE) module into the generator. The module dynamically decouples decoder features by frequency and uses hierarchical routing to adaptively fuse expert outputs within the low- and high-frequency groups. The four expert branch architectures are designed for smooth structure preservation, texture generation, pseudo high-frequency suppression, and boundary preservation, respectively. The Prior Guided Routing Bridge (PGRB) further injects raw SAR structural priors into the routing process, reducing the interference of speckle residuals and partially synthesized or unstable textures on expert selection. 
To enhance local cross-frequency transformations while maintaining perceptual and relational consistency at the output level, we introduce a Relational Perceptual Consistency Loss (RPCL) that leverages a frozen DINO encoder to constrain multilevel token representations and their self-similarity relations, complementing pixel reconstruction and adversarial supervision in terms of local perceptual content and nonlocal relational patterns.
Experiments, ablations, and structural analyses on three benchmark datasets show that CFMoE-GAN achieves a more stable overall performance across reconstruction accuracy, perceptual quality, structural texture consistency, and spectral preservation.
Nevertheless, the proposed method still has some limitations. CFMoE-GAN has higher inference latency and peak GPU memory usage than the GAN baselines evaluated, and further optimization is needed in settings with limited resources. The model relies on supervision from paired SAR--optical samples, and residual registration errors may affect pixel constraints and feature constraints at individual spatial locations, resulting in blurred boundaries or structural shifts. Under strong speckle, layover, and shadow conditions, noise interference, response mixing, or missing observational information may also lead to spurious textures and local structural distortions. In addition, we have not yet conducted independent transfer experiments across datasets, controlled tests of speckle and resolution variations, or dedicated comparisons under semi-supervised or weakly supervised settings; improvements in image quality also do not directly imply gains in downstream task performance. Future work will explore lightweight expert sharing and sparse routing compression, controlled evaluation under registration errors and imaging degradation, and modeling across spatial frequencies under unpaired, semi-supervised, or weakly supervised conditions, with transfer across datasets and evaluations on tasks such as land cover classification and object detection used to assess the method's scope of applicability and practical benefits.

\section*{Author contributions}

CRediT: He Gao: Methodology, Formal analysis, Investigation, Data curation, Visualization, and Writing -- original draft. Baoxiang Huang: Conceptualization, Methodology, Supervision, Project administration, Funding acquisition, and Writing -- review and editing. Milena Radenkovic: Validation and Writing -- review and editing. Ge Chen: Resources, Supervision, Funding acquisition, and Writing -- review and editing. All authors have read and approved the final version of the manuscript.

\section*{Disclosure statement}
No potential conflict of interest was reported by the authors.

\section*{Funding}

This research was financially supported by the National Natural Science Foundation of China (No.42276203, 42530404) and the Discipline Cluster Research Project of Qingdao University "Deep mining, and intelligent prediction of multimodal big data for marine ecological disasters"(Grant No.XT2024101).

\section*{Data availability statement}

The SAR2Opt dataset is available at \url{https://github.com/MarsZhaoYT/SAR2Opt-Heterogeneous-Dataset}~\citep{zhao2022comparative}. The official access page for the UNICORN dataset used in the PBVS 2023 image translation challenge is
\url{https://codalab.lisn.upsaclay.fr/competitions/9968}~\citep{low2023multi}.
Access instructions for the QXS--SAROPT dataset are provided at \url{https://github.com/yaoxu008/QXS-SAROPT}~\citep{huang2021qxs}.
The source code for CFMoE-GAN is available at \url{https://github.com/ghsticker/CFMoE-GAN}.

\bibliographystyle{tfcad}
\bibliography{cas-refs}

\end{document}